\pdfoutput=1
\documentclass[10pt,twocolumn,letterpaper]{article}

\usepackage[pagenumbers]{cvpr}

\usepackage{microtype}
\usepackage{multirow}
\usepackage{colortbl}
\usepackage{tabularx}
\usepackage{placeins}

\newcolumntype{Y}{>{\centering\arraybackslash}X}
\definecolor{rankfirst}{RGB}{169,214,160}
\definecolor{ranksecond}{RGB}{224,241,219}
\newcommand{\first}[1]{\cellcolor{rankfirst}#1}
\newcommand{\second}[1]{\cellcolor{ranksecond}#1}

\newcommand{\method}{AquaStream\xspace}
\newcommand{\dataset}{Turbid3D\xspace}

\definecolor{cvprblue}{rgb}{0.21,0.49,0.74}
\usepackage[breaklinks,colorlinks,allcolors=cvprblue,
  pdftitle={AquaStream: Feedforward Streaming 3D Reconstruction in Underwater Environments},
  pdfauthor={Cunhao Zhu, Zhiheng Zhang, Dongliang Xu, Yanzhe Ji, Zihao Tang, Tianyu Wang, Yue Yao, Chi Harold Liu}
]{hyperref}

\AtBeginDocument{%
  \crefname{appendix}{Sec.}{Secs.}%
  \Crefname{appendix}{Section}{Sections}%
}

\renewcommand{\paragraph}[1]{\par\smallskip\noindent\textbf{#1}\hspace{1em}}

\title{AquaStream: Feedforward Streaming 3D Reconstruction \\ in Underwater Environments}

\author{Cunhao Zhu$^{1}$, Zhiheng Zhang$^{1}$, Dongliang Xu$^{1}$, Yanzhe Ji$^{2}$,\\
  Zihao Tang$^{3}$, Tianyu Wang$^{4}$, Yue Yao$^{1}$, Chi Harold Liu$^{3}$\\[4pt]
  \normalsize $^{1}$Shandong University \quad $^{2}$Australian National University\\
  \normalsize $^{3}$Beijing Institute of Technology \quad $^{4}$Mohamed bin Zayed University of Artificial Intelligence
}

\begin{document}
\twocolumn[{%
  \renewcommand\twocolumn[1][]{#1}%
  \vspace*{-1.8em}%
  \maketitle
  \vspace*{-2.2em}%
  \begin{center}
    \centering
    \captionsetup{type=figure}
    \includegraphics[width=0.88\textwidth]{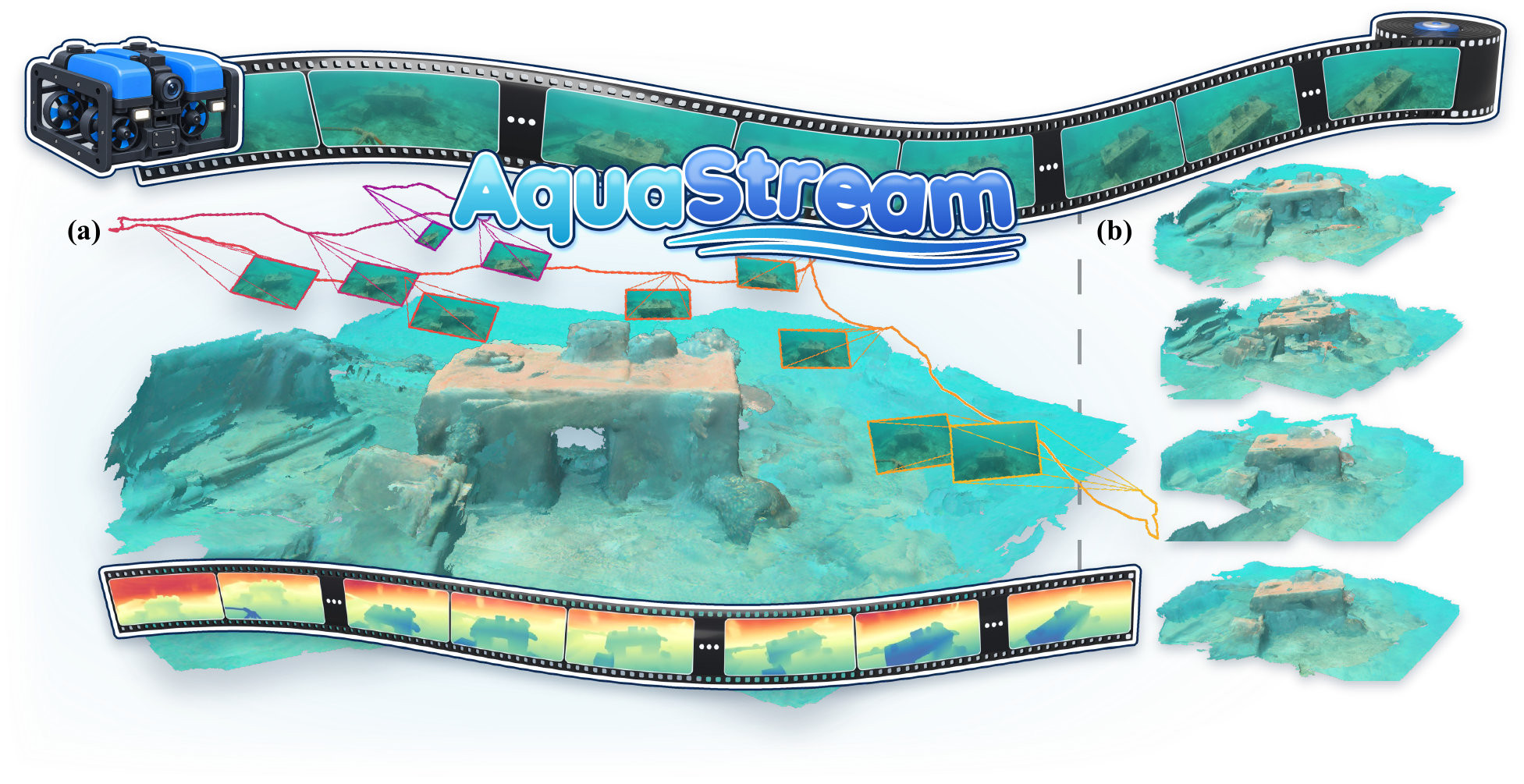}
    \captionof{figure}{\textbf{Streaming 3D reconstruction in underwater environments.}
      (a) From a streaming underwater video, \method estimates camera poses, per-frame depth maps, and a dense 3D point cloud.
      (b) Reconstructions of the same sequence by existing streaming methods, from top to bottom: StreamVGGT~\cite{streamVGGT}, HorizonStream~\cite{cheng2026horizonstream}, CUT3R~\cite{wang2025continuous}, and TTT3R~\cite{chen2025ttt3r}.}
    \label{fig:teaser}
  \end{center}%
  \vspace{0.2em}
}]

\begin{abstract}
  Streaming 3D reconstruction is essential for underwater robots to perceive scene geometry and estimate camera motion as they explore unfamiliar environments. However, compared with ground 3D reconstruction, underwater streaming 3D reconstruction remains challenging: 1) water turbidity makes it difficult to extract reliable visual features, 2) weak textures and poor visibility in underwater scenes make scale estimation unreliable and 3) open-water regions are often reconstructed as spurious 3D points. To address these challenges, in this paper, we present AquaStream, the first feedforward streaming model designed for 3D geometry reconstruction in underwater environments. Specifically, first, we add a lightweight module to restore underwater features to their appearance without turbidity, with a gate that controls the restoration based on water clarity. Second, we introduce a training-free method that checks scale reliability and aligns consecutive video chunks to maintain scale consistency. Third, we train the model to assign low confidence to open-water regions to filter them out during reconstruction. Combining these, AquaStream achieves state-of-the-art performance compared with existing ground reconstruction methods, achieving a sequence-level depth error of 17.1\% on FLSea-VI bench. Furthermore, we show that AquaStream remains robust under increasingly severe underwater visual degradation.
\end{abstract}

\section{Introduction}
\label{sec:intro}

Streaming 3D reconstruction estimates camera poses and dense scene geometry from a video as the frames arrive, using only the current and past frames.
It is essential for underwater robots, which need to perceive scene geometry and estimate camera motion while they explore unfamiliar environments.
Recent feedforward reconstruction models~\cite{wang2024dust3r,leroy2024mast3r,wang2025vggt,wang2025pi} directly regress dense geometry from images, and streaming models~\cite{wang2024spann3r,wang2025continuous,streamVGGT,stream3r2025,chen2025ttt3r,cheng2026longstream,cheng2026horizonstream} further process frames incrementally with a memory of past frames.
However, these models are developed and evaluated mainly on terrestrial scenes.

Underwater scenes raise three challenges for streaming 3D reconstruction.
First, light is attenuated and scattered as it travels through water~\cite{akkaynak2018revised}, so that image contrast decreases and fine details are lost as turbidity increases, which makes it difficult to extract reliable visual features.
Second, underwater scenes often have weak textures, such as sandy seabeds, and visibility is limited to a short range, which makes scale estimation unreliable.
On the long sequences of FLSea-VI~\cite{flsea}, for example, the depth error of six existing streaming models is 7.0\% to 14.1\% when each frame is aligned to the ground truth with its own scale, but rises to 24.9\% to 49.7\% when a single scale is used for the whole sequence (the sequence-level depth error).
Third, a large part of an underwater image is often open water, where no surface is visible, yet existing models still predict depth there, and these predictions appear as spurious 3D points in the reconstruction.

To address these challenges, we present \method, the first feedforward streaming model designed for 3D geometry reconstruction in underwater environments.
Existing underwater reconstruction methods rely on per-scene optimization of radiance fields~\cite{levy2023seathrunerf,li2025watersplatting,yang2025seasplat}, on SLAM systems that iteratively optimize poses and maps~\cite{liu2025duvslam,wang2026watersplatslam,xu2026aquaflow}, or on offline feedforward models with global attention over all frames~\cite{wat3r,xu2026wat3r}.
In contrast, \method predicts the depth map and camera pose of each incoming frame in a single forward pass and accumulates them into a dense 3D point cloud (\cref{fig:teaser}).

\begin{figure*}[t]
  \centering
  \includegraphics[width=0.86\textwidth]{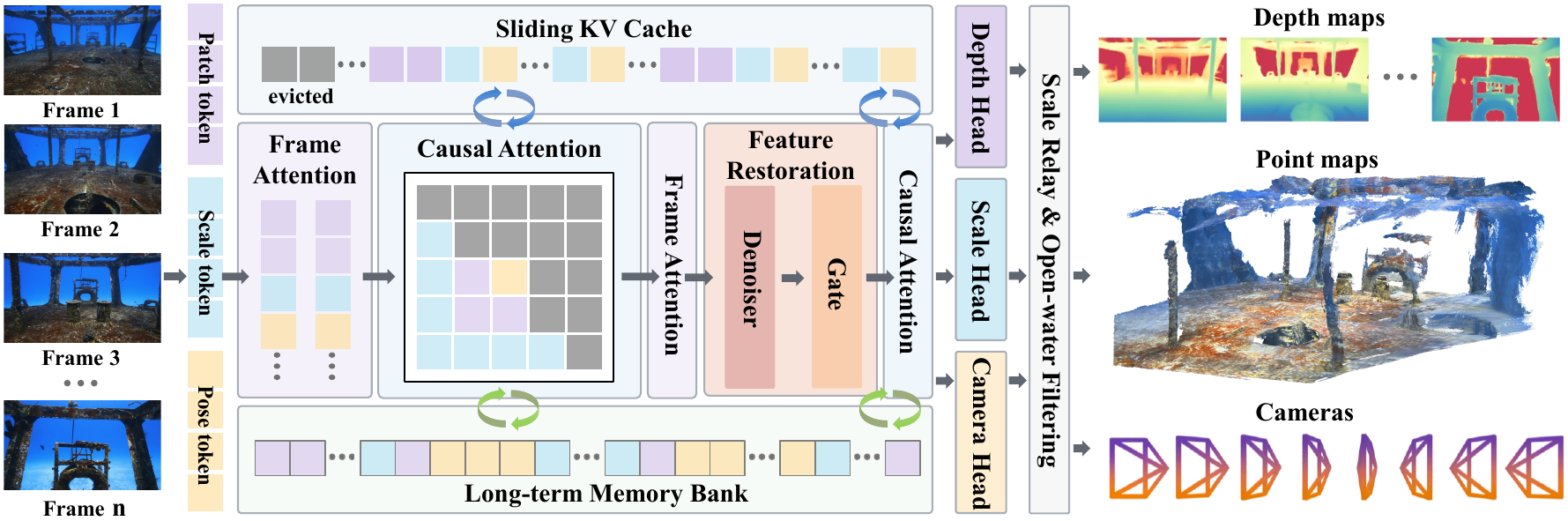}
  \caption{\textbf{Overview of \method.}
    Each incoming frame is encoded into patch, scale, and pose tokens, which are processed by alternating frame attention and causal attention over a sliding KV cache and a long-term memory bank.
    A feature restoration module, consisting of a denoiser and a gate, restores water-degraded features.
    The depth, scale, and camera heads predict depth maps, point maps, and camera poses, which are then processed by scale relay and open-water filtering.}
  \label{fig:overview}
\end{figure*}

\method builds on a pretrained streaming backbone and addresses the three challenges with three components (\cref{fig:overview}).
First, a lightweight feature restoration module restores the features of an underwater frame towards the features the model would produce for the same scene without turbidity, and a gate controls how strongly the restoration is applied according to the water clarity of each frame.
Second, scale relay, a training-free method, checks the reliability of the scale that the model predicts for each chunk of the video and, when the scale is unreliable, aligns the depth of consecutive chunks at their boundary so that one scale is carried through the sequence.
Third, open-water filtering trains the model to assign low confidence to open-water regions, so that they are removed by confidence thresholding during reconstruction.

On FLSea-VI, \method achieves the lowest sequence-level depth error among all compared methods, 17.1\%, compared with 24.9\% for LongStream~\cite{cheng2026longstream}, the best streaming baseline.
On Water3D~\cite{wat3r}, it achieves the lowest mean point-cloud error among the online methods, while running at the highest frame rate among the streaming methods.
On SOTRUE~\cite{sotrue}, whose sequences are recorded at six turbidity levels, \method remains robust as the visual degradation becomes increasingly severe.
We also build \dataset, a set of paired clear and turbid sequences rendered with physics-based rendering, which we use for training and, on held-out scenes, for evaluation.
On these scenes, \method achieves the lowest depth and trajectory errors among the streaming methods.

\section{Related work}
\label{sec:related}

\paragraph{Streaming 3D reconstruction.}
DUSt3R~\cite{wang2024dust3r} and MASt3R~\cite{leroy2024mast3r} predict pointmaps from image pairs and require a global alignment when more than two images are provided.
VGGT~\cite{wang2025vggt} and $\pi^3$~\cite{wang2025pi} jointly predict geometry and camera poses for arbitrary image collections, but must reprocess the entire sequence whenever a new frame arrives.
Streaming methods instead keep a memory of past frames, such as a spatial memory in Spann3R~\cite{wang2024spann3r}, a persistent state in CUT3R~\cite{wang2025continuous}, a causal key-value cache in StreamVGGT~\cite{streamVGGT} and STream3R~\cite{stream3r2025}, or fast weights updated online in TTT3R~\cite{chen2025ttt3r} and the streaming extension of ZipMap~\cite{jin2026zipmap}.
More recent methods focus on suppressing scale drift over long sequences.
LASER~\cite{ding2026laser} converts offline models into streaming systems by segmenting depth into layers and aligning per-layer scale factors across overlapping windows without retraining, while DyFN~\cite{lyu2026dyfn} modulates feature statistics with a lightweight causal module.
LongStream~\cite{cheng2026longstream} predicts keyframe-relative poses and disentangles scale from geometry via orthogonal scale learning, and HorizonStream~\cite{cheng2026horizonstream} recovers metric scale and pose from a persistent geometric state through metric readout tokens.
Unlike the overlapping-window alignment of LASER, our scale relay checks scale reliability before aligning consecutive video chunks.

\paragraph{Underwater 3D reconstruction.}
Optimization-based methods incorporate the underwater image formation model into per-scene radiance fields.
SeaThru-NeRF~\cite{levy2023seathrunerf} separates the direct and backscatter components in a NeRF, while WaterSplatting~\cite{li2025watersplatting}, SeaSplat~\cite{yang2025seasplat}, and WaterClear-GS~\cite{zhang2026waterclear} extend this formulation to 3D Gaussian Splatting, though all rely on camera poses from Structure-from-Motion.
Online SLAM systems perform tracking and mapping jointly.
DUV-SLAM~\cite{liu2025duvslam} accounts for depth uncertainty and the medium, while WaterSplat-SLAM~\cite{wang2026watersplatslam} and AquaFlow~\cite{xu2026aquaflow} build medium-aware Gaussian maps online.
Among feedforward models, Wat3R~\cite{wat3r} adapts VGGT to underwater video through cross-domain semi-supervised learning, and WAT3R~\cite{xu2026wat3r} integrates a degradation adaptation module into a $\pi^3$-style network, but both operate offline with global attention over all frames.
Closest to our setting, NemoSplat~\cite{guo2026nemosplat} also estimates camera poses and depth with a streaming geometry transformer~\cite{streamVGGT}, but uses them to predict 4D Gaussians for novel view synthesis and evaluates geometry only through camera tracking on synthetic sequences.
In contrast, \method is a feedforward streaming model for 3D geometry reconstruction, evaluated on real underwater depth, pose, and point-cloud benchmarks.

\section{Method}
\label{sec:method}

\subsection{Preliminaries}
\label{sec:method:prelim}

\paragraph{Task.}
Given an underwater video $\{I_t\}_{t=1}^{T}$ that arrives frame by frame, streaming 3D reconstruction predicts for every frame $t$, using only $I_{1:t}$, a metric depth map $D_t$ with a per-pixel confidence $C_t$ and a camera pose $P_t \in \mathrm{SE}(3)$.
Back-projecting the depth maps with the predicted camera poses yields the point cloud of the scene.

\paragraph{Streaming backbone.}
\method builds on HorizonStream~\cite{cheng2026horizonstream}.
This backbone processes the video sequentially in $21$-frame computational chunks after a first chunk of $10$ frames, and carries information across chunks in a KV cache over a sliding window and a long-term memory bank.
Each frame is represented by patch tokens, pose tokens, and a scale token, and the $24$ layers of the backbone, indexed from $0$, alternate frame-attention blocks within each frame and causal-attention blocks across frames.
A DPT head~\cite{ranftl2021vision} predicts raw depth $\hat{D}_t$ and confidence $C_t$, and a camera head predicts the camera pose from the pose tokens of a local window of $10$ frames.
A scale head predicts a metric scale $s_t$ from the scale token, which rescales both the depth, $D_t = s_t \hat{D}_t$, and the camera translations.

\paragraph{Underwater image formation.}
Underwater, the light reaching the camera from a surface at distance $z$ is~\cite{akkaynak2018revised}
\begin{equation}
  I = J\, e^{-\beta_D z} + B^{\infty}\bigl(1 - e^{-\beta_B z}\bigr),
  \label{eq:formation}
\end{equation}
where $J$ is the unattenuated scene radiance, $B^{\infty}$ the veiling light, and $\beta_D, \beta_B$ the per-channel attenuation and backscatter coefficients.
Forward scattering additionally blurs $J$.

\subsection{Feature restoration}
\label{sec:method:restore}

As the direct signal in \cref{eq:formation} decays with distance while backscatter and forward scattering intensify, images suffer from contrast degradation and loss of fine detail, making it difficult to extract reliable visual features.
We therefore restore the features at an intermediate layer of the backbone and, since underwater conditions vary widely in turbidity and degradation severity, modulate the restoration per frame with a gate.

\paragraph{Denoiser.}
We insert a causal denoiser $\mathcal{R}$ after the frame-attention block of layer $8$ and before its causal-attention block, so that features are restored prior to cross-frame feature matching.
Let $x_t \in \mathbb{R}^{N \times 1024}$ denote the patch tokens of frame $t$ at layer $8$, and $\mu, \sigma \in \mathbb{R}^{1024}$ the channel-wise mean and standard deviation computed on clean clips.
The denoiser consists of $6$ transformer blocks with an embedding dimension of $512$, each applying intra-frame self-attention, cross-attention to cached tokens at the same spatial location in previous keyframes, and an MLP.
After normalizing its inputs by $\mu$ and $\sigma$, $\mathcal{R}$ predicts a residual to yield the restored tokens $d_t$,
\begin{equation}
  d_t = x_t + \sigma \odot \mathcal{R}\bigl(x_t, \{d_k\}_{k \in \mathcal{K}_t}\bigr),
\end{equation}
where $\mathcal{K}_t$ is the set of the most recent $K{=}3$ keyframes before frame $t$, selected every $8$ frames, and $d_k$ denotes the restored tokens cached at keyframe $k$.
The output projection of $\mathcal{R}$ is initialized to zero so that it starts as the identity mapping.

\begin{figure}[t]
  \centering
  \includegraphics[width=\linewidth]{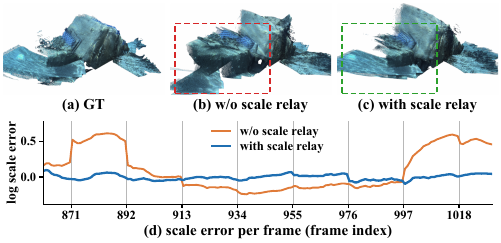}
  \caption{\textbf{Scale relay on a real underwater sequence.}
    Frames 860--1030 of a sequence from FLSea-VI~\cite{flsea}.
    Without scale relay, the object is duplicated (red box).
    (d)~Median log ratio of predicted to reference depth per frame; vertical lines mark chunk boundaries.}
  \label{fig:scale}
\end{figure}

\paragraph{Gate.}
To adapt the restoration strength to the degradation severity of each frame without perturbing clearer views, a lightweight gate $g$ modulates the residual via
\begin{equation}
  \tilde{x}_t = x_t + w_t\,(d_t - x_t), \quad w_t = g\bigl(\phi(x_t, d_t - x_t)\bigr),
\end{equation}
where $w_t \in [0, 1]$, $\phi$ concatenates the channel-wise mean and standard deviation of $(x_t - \mu)/\sigma$ and $(d_t - x_t)/\sigma$, and $g$ is a $2$-layer MLP with a sigmoid activation.
The modulated tokens $\tilde{x}_t$ are then fed into the causal-attention block of layer~$8$.

\paragraph{Training objective.}
We train $\mathcal{R}$ via self-distillation without 3D supervision on paired clips, a clean clip and a more turbid counterpart (\cref{sec:method:train}).
Using the backbone's own layer-$8$ tokens $c_t$ on the clean clip as targets, we minimize the channel-wise normalized MSE and a cosine similarity loss,
\begin{equation}
  \mathcal{L}_{\mathrm{rest}} = \bigl\| \tfrac{d_t - c_t}{\sigma} \bigr\|_2^2 + \lambda_{\cos} \bigl(1 - \cos(d_t, c_t)\bigr),
\end{equation}
with $\lambda_{\cos}{=}0.1$.
Since $\mathcal{L}_{\mathrm{rest}}$ does not directly supervise the predicted geometry, we also pass the restored tokens through the frozen subsequent layers and prediction heads, requiring the predicted depth $D_t$ and relative camera poses to match those of the clean clip.
With $\delta_t = \log D_t - \log D^{c}_t$, where $D^{c}_t$ is the depth predicted on the clean clip, the geometric loss is
\begin{equation}
  \mathcal{L}_{\mathrm{geo}} = \lambda_{s}\, \bar{\delta}_t^{\,2} + \frac{\sum_{p \in \mathcal{M}_t} C^{c}_t(p)\, \bigl|\delta_t(p) - \bar{\delta}_t\bigr|}{\sum_{p \in \mathcal{M}_t} C^{c}_t(p)} + \mathcal{L}_{\mathrm{pose}},
\end{equation}
where $C^{c}_t(p)$ is the clean-clip confidence at pixel $p$, $\bar{\delta}_t$ is the confidence-weighted mean of $\delta_t$, $\mathcal{M}_t$ excludes the $2\%$ largest residuals, $\lambda_{s}{=}20$, and $\mathcal{L}_{\mathrm{pose}}$ penalizes relative rotation and translation direction errors.
For the gate, minimizing $\|(x_t + w(d_t - x_t) - c_t)/\sigma\|_2^2$ on a training pair admits a closed-form solution,
\begin{equation}
  w_t^{*} = \operatorname{clip}\Bigl(\tfrac{\langle (d_t - x_t)/\sigma,\; (c_t - x_t)/\sigma\rangle}{\|(d_t - x_t)/\sigma\|_2^2},\, 0,\, 1\Bigr),
\end{equation}
with $w_t^{*}{=}0$ for clean inputs where $c_t{=}x_t$, and we fit $g$ to $w_t^{*}$ with a binary cross-entropy loss.

\begin{figure}[t]
  \centering
  \includegraphics[width=\linewidth]{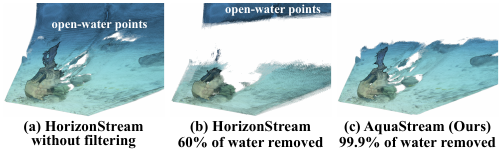}
  \caption{\textbf{Open water on a real underwater video.}
    (a)~The backbone reconstructs open water as spurious 3D points.
    (b)~Removing $60\%$ of them by confidence keeps only 20\% of the scene.
    (c)~Our open-water filtering removes 99.9\% of them and keeps 97\% of the scene.}
  \label{fig:openwater}
\end{figure}

\begin{figure*}[t]
  \centering
  \includegraphics[width=0.86\linewidth]{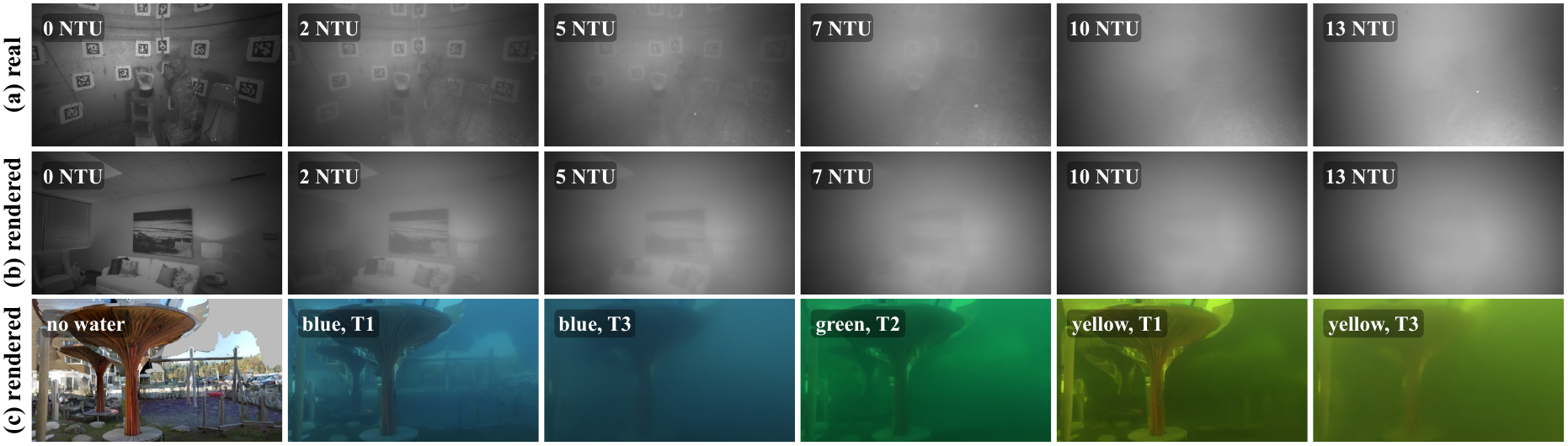}
  \caption{\textbf{Rendered turbid water of \dataset.}
    (a)~Real frames of SOTRUE~\cite{sotrue} at its six turbidity levels.
    (b)~A Replica~\cite{replica} scene rendered in our turbid-tank setting at the same levels.
    (c)~An outdoor scene of ETH3D~\cite{eth3d} rendered without water and in blue, green, and yellow water, where T1 to T3 denote increasing turbidity.}
  \label{fig:paired}
\end{figure*}

\subsection{Scale relay}
\label{sec:method:scale}

The backbone predicts the per-frame scales $s_t$ independently for each chunk, and low-texture regions and limited visibility make this prediction unstable underwater.
On real underwater sequences of FLSea-Stereo~\cite{flsea}, the log scale error of the predicted depth changes by 0.054--0.067 across chunk boundaries, compared with 0.003--0.005 between consecutive frames within a chunk.
This leads to scale inconsistency across chunks and accumulated scale drift over the sequence (\cref{fig:scale}).
We therefore introduce scale relay, a training-free and causal procedure that estimates how reliable the predicted scale of each chunk is and, when it is unreliable, aligns the scale of the chunk to the previous chunk.

\paragraph{Scale reliability.}
When the scale prediction is reliable, the per-frame scales $s_t$ within a chunk are consistent with each other.
Let $j_b$ denote the median of the frame-to-frame variation $|\log s_{t+1} - \log s_t|$ over the frames of chunk $b$.
We smooth it over the preceding chunks with an exponential moving average $e_b = (1-\alpha)\, e_{b-1} + \alpha\, j_{b-1}$ with $\alpha \in (0, 1)$, and define the reliability of the scale of chunk $b$ as
\begin{equation}
  w_b = \operatorname{sigmoid}\bigl((\theta - e_b)/\kappa\bigr),
\end{equation}
where $\theta$ is a threshold and $\kappa$ a temperature, so that $w_b$ approaches $1$ when the scale varies little within the preceding chunks and $0$ otherwise.

\paragraph{Scale alignment.}
When the predicted scale is unreliable, we propagate the scale of the first chunk and keep the depth continuous across chunk boundaries.
Let $m_t$ denote the median of the raw depth $\hat{D}_t$ and $a_b$ the first frame of chunk $b$.
Assuming that consecutive frames observe the scene at similar depth, we accumulate the change of $\log m_t$ across chunk boundaries into an offset
\begin{equation}
  c_b = (1 - \lambda)\bigl(c_{b-1} + \log m_{a_b - 1} - \log m_{a_b}\bigr),
\end{equation}
where $c_1{=}0$ and the decay factor $\lambda$ keeps the accumulated offset bounded.
The scale of frame $t$ in chunk $b$ is then
\begin{equation}
  \log s'_t = w_b \log s_t + (1 - w_b)\bigl(\log s_{\mathrm{init}} + c_b\bigr),
\end{equation}
where $s_{\mathrm{init}}$ is the scale predicted for the first chunk, which is left unchanged.
The final depth is $D_t = s'_t \hat{D}_t$, and the camera translations are rescaled by the same factor.

\subsection{Open-water filtering}
\label{sec:method:conf}

In open-water regions, the camera observes only the water column, so $z \to \infty$ in \cref{eq:formation} and the image approaches the veiling light $B^{\infty}$.
The backbone still predicts depth for these pixels, so open water is reconstructed as spurious 3D points, and a confidence threshold that removes these points also removes most of the scene (\cref{fig:openwater}b).
We therefore train the depth head to assign low confidence to open-water regions while preserving its confidence on surfaces.

The depth head outputs the confidence as $C_t = 1 + \exp(\ell_t)$~\cite{wang2024dust3r}, and we supervise $\ell_t$ directly.
Let $\ell^{0}_t$ denote the output of the released backbone for the same input, $\Omega_t$ the set of open-water pixels of a training frame, \ie, the pixels without valid ground-truth depth, and $\bar{\Omega}_t$ the remaining pixels.
The confidence loss is
\begin{equation}
  \makebox[\dimexpr\linewidth-3em\relax][l]{\hspace*{-0.65em}\small$\begin{aligned}
      &\mathcal{L}_{\mathrm{conf}} = \lambda_{\mathrm{surf}}\,\mathcal{L}_{\mathrm{surf}} + \lambda_{\mathrm{water}}\,\mathcal{L}_{\mathrm{water}} + \lambda_{\mathrm{smooth}}\,\mathcal{L}_{\mathrm{smooth}}, \\
      &\mathcal{L}_{\mathrm{surf}} = \tfrac{1}{|\bar{\Omega}_t|} \textstyle\sum_{p \in \bar{\Omega}_t} \bigl|\ell_t(p) - \ell^{0}_t(p)\bigr|, \\
      &\mathcal{L}_{\mathrm{water}} = \tfrac{1}{|\Omega_t|} \textstyle\sum_{p \in \Omega_t} \max\bigl(0,\, \ell_t(p) - \tau\bigr).
    \end{aligned}$}
\end{equation}
The surface term keeps the confidence on surfaces close to that of the released backbone, the water term penalizes open-water pixels whose $\ell_t$ exceeds a threshold $\tau$, and $\mathcal{L}_{\mathrm{smooth}}$ is an edge-aware smoothness loss~\cite{godard2017unsupervised} on $\ell_t$.
At inference, points with $\ell_t \le \tau$ are filtered out during reconstruction (\cref{fig:openwater}c).

\begin{figure*}[t]
  \centering
  \includegraphics[width=0.86\textwidth]{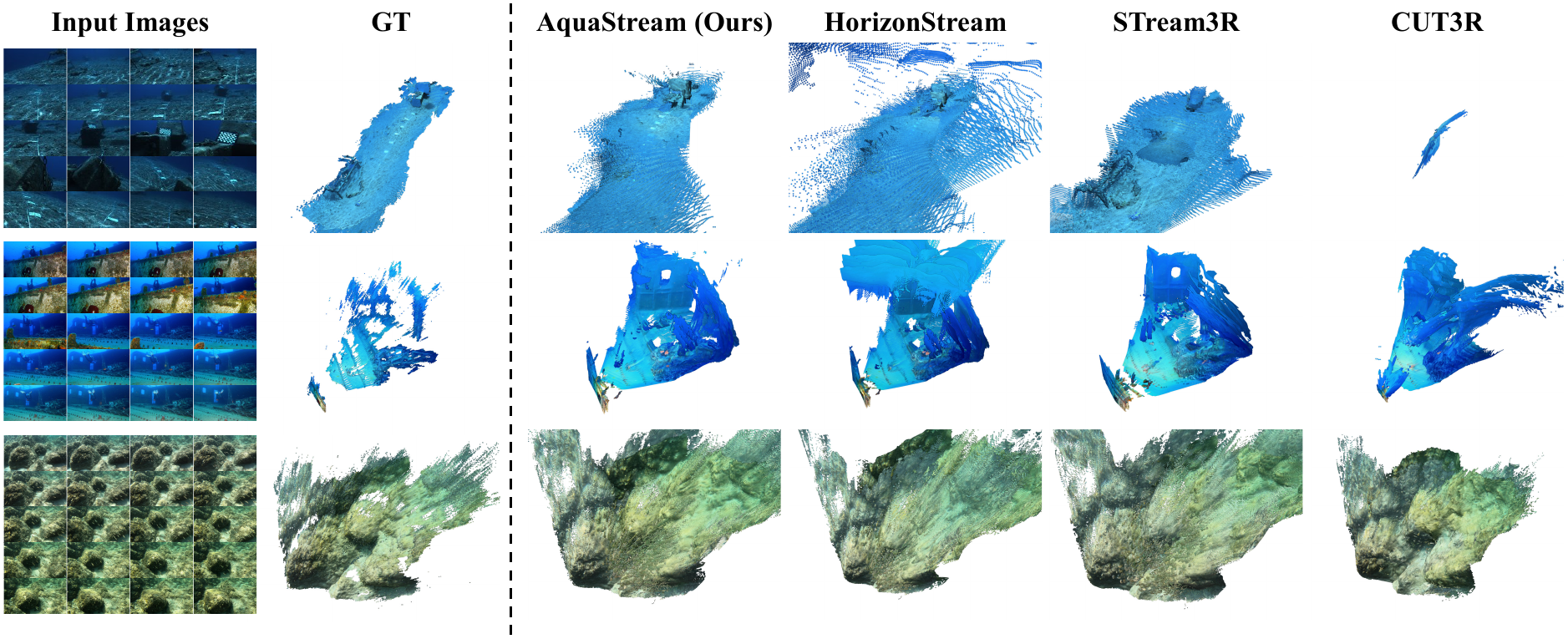}
  \caption{\textbf{Qualitative comparison of 3D reconstruction.}
    Top: a sequence of 1,428 frames from FLSea-VI. Middle and bottom: two scenes of Water3D with 20 views each.
    GT is the reference depth placed with the reference camera poses, and each reconstruction is aligned to it with a single similarity transform.}
  \label{fig:qualitative}
\end{figure*}

\begin{table*}[t]
  \centering
  \small
  \renewcommand{\arraystretch}{1.0}
  \setlength{\tabcolsep}{4pt}
  \begin{tabularx}{\textwidth}{c@{\hspace{8pt}}l*{9}{Y}}
    \toprule
    & \multirow{2}{*}[-0.75ex]{Method} & \multicolumn{3}{c}{FLSea-VI Canyons} & \multicolumn{3}{c}{FLSea-VI Red Sea} & \multicolumn{2}{c}{Water3D} & \\
    \cmidrule(lr){3-5}\cmidrule(lr){6-8}\cmidrule(lr){9-10}
    & & Frame$\downarrow$ & Seq.$\downarrow$ & ATE$\downarrow$ & Frame$\downarrow$ & Seq.$\downarrow$ & ATE$\downarrow$ & Mean$\downarrow$ & Med.$\downarrow$ & FPS$\uparrow$ \\
    \midrule
    \multirow{3}{*}{\rotatebox[origin=c]{90}{\footnotesize Offline}} & Wat3R~\cite{wat3r} & 0.056 & 0.245 & 0.623 & 0.045 & 0.311 & 1.492 & 0.461 & 0.156 & -- \\
    & $\pi^3$~\cite{wang2025pi} & 0.081 & 0.264 & 0.616 & 0.046 & 0.196 & 1.660 & 0.520 & 0.168 & -- \\
    & VGGT~\cite{wang2025vggt} & 0.084 & 0.571 & 1.048 & 0.064 & 0.579 & 1.836 & 0.704 & 0.199 & -- \\
    \midrule
    \multirow{2}{*}{\rotatebox[origin=c]{90}{\footnotesize SLAM}} & \rule{0pt}{2.4ex}MASt3R-SLAM~\cite{murai2024_mast3rslam} & 0.119 & 0.458 & 1.032 & 0.087 & 0.334 & 1.811 & 1.169 & 0.355 & 14.9 \\
    & \rule[-1.1ex]{0pt}{1.1ex}WaterSplat-SLAM~\cite{wang2026watersplatslam} & 0.113 & 0.438 & 0.923 & 0.079 & 0.269 & 1.571 & 1.042 & 0.309 & 8.6 \\
    \midrule
    \multirow{7}{*}{\rotatebox[origin=c]{90}{\footnotesize Streaming}} & CUT3R~\cite{wang2025continuous} & 0.160 & 0.742 & 3.468 & 0.131 & 0.374 & 3.668 & 1.676 & 0.975 & 9.6 \\
    & TTT3R~\cite{chen2025ttt3r} & 0.148 & 0.566 & 2.273 & 0.123 & 0.379 & 2.909 & 1.655 & 0.933 & 9.4 \\
    & StreamVGGT~\cite{streamVGGT} & \first{0.082} & 0.332 & 0.961 & 0.072 & 0.482 & 1.635 & 0.851 & 0.311 & 7.1 \\
    & STream3R~\cite{stream3r2025} & \second{0.084} & \second{0.268} & 0.933 & \first{0.063} & 0.405 & 1.703 & \second{0.808} & \first{0.214} & \second{10.2} \\
    & LongStream~\cite{cheng2026longstream} & 0.089 & 0.317 & 0.985 & 0.069 & \second{0.215} & 1.998 & 0.832 & 0.418 & 6.0 \\
    & HorizonStream~\cite{cheng2026horizonstream} & 0.090 & 0.340 & \second{0.593} & 0.071 & 0.286 & \first{1.570} & 1.114 & 0.544 & 6.2 \\
    \cmidrule(l){2-11}
    & \textbf{\method (Ours)} & \second{0.084} & \first{0.169} & \first{0.480} & \second{0.066} & \first{0.171} & \second{1.589} & \first{0.576} & \second{0.223} & \first{11.9} \\
    \bottomrule
  \end{tabularx}
  \caption{\textbf{Comparison with existing methods on real underwater benchmarks.}
    Frame and Seq.\ denote the per-frame and sequence-level depth errors, and ATE is in meters.
    Among the streaming methods, the best and second-best results are highlighted in dark and light green.
    Offline models access future frames and are listed as references.}
  \label{tab:main}
\end{table*}

\subsection{Paired training data}
\label{sec:method:train}

Since underwater data with ground-truth 3D annotations are scarce~\cite{wat3r}, especially in turbid water, we synthesize turbid clips from clean clips, as is common for underwater training data~\cite{wat3r,xu2026wat3r,zhang2024atlantis,lin2025tide}, and train all learned components on pairs of a clean clip and a more turbid version of the same clip.
Following~\cite{wat3r,xu2026wat3r}, we apply the image formation model of \cref{eq:formation} with a forward-scattering blur to clips with known distance $z$, and sample the attenuation and backscatter coefficients while enforcing that red attenuates faster than green and blue~\cite{akkaynak2019seathru}.
We use the synthetic underwater scenes of TartanAir~\cite{tartanair}, the clear-water stereo footage of FLSea-Stereo~\cite{flsea}, and real underwater videos~\cite{uveb,webuot} with the depth predicted by Wat3R~\cite{wat3r}.

We additionally build \dataset, paired clips rendered with physics-based rendering in Blender~\cite{blender} (\cref{fig:paired}).
For training, we fill indoor scenes of Replica~\cite{replica} with water whose absorption and scattering coefficients follow the inherent optical properties of Jerlov water types~\cite{jerlov,solonenko2015iop}, and render the same camera trajectory with and without water, in blue, green, and yellow water at several turbidity levels.
To cover turbid tank recordings, we also render the Replica scenes in grayscale with artificial illumination from a lamp attached to the camera, with contrast and brightness calibrated to the validation trial of SOTRUE~\cite{sotrue}.
For evaluation, we render 8 indoor scenes of Neural RGB-D~\cite{nrgbd} and 3 outdoor scenes of ETH3D~\cite{eth3d} in blue, green, and yellow water at three turbidity levels, and none of these scenes is used for training (\cref{sec:exp:turbid}).

\section{Experiments}
\label{sec:Experiments}

\subsection{Experimental setup}
\label{sec:exp:setup}

\begin{figure*}[t]
  \centering
  \includegraphics[width=0.86\textwidth]{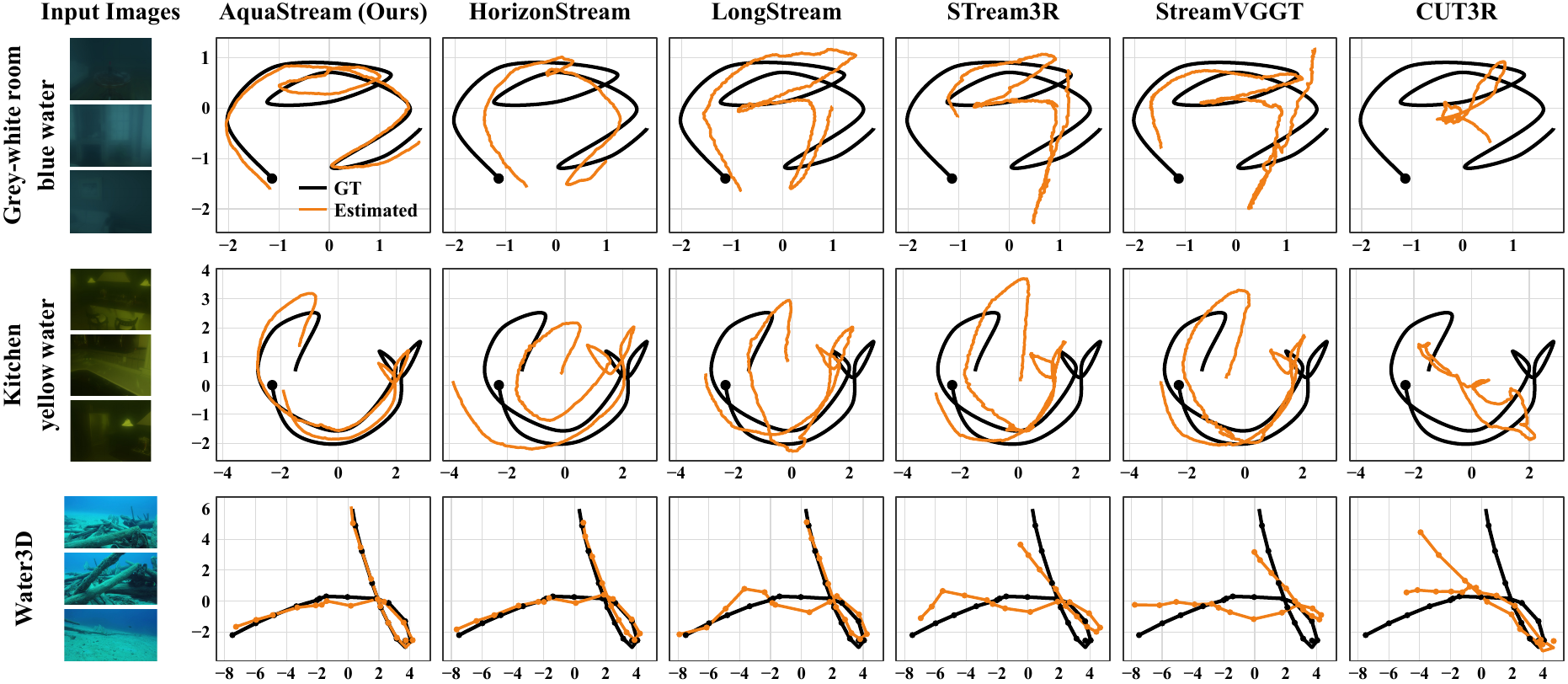}
  \caption{\textbf{Comparison of camera trajectories} after Sim(3) alignment, on two sequences of \dataset and a scene of Water3D with 20 views.
    Axes are in meters for \dataset; the reference poses of Water3D have no metric scale.}
  \label{fig:trajectory}
\end{figure*}

\begin{table*}[t]
  \centering
  \small
  \renewcommand{\arraystretch}{1.0}
  \setlength{\tabcolsep}{4pt}
  \begin{tabularx}{\textwidth}{c@{\hspace{8pt}}l*{9}{Y}}
    \toprule
    & \multirow{2}{*}[-0.75ex]{Method} & \multicolumn{3}{c}{SOTRUE (real)} & \multicolumn{3}{c}{\dataset indoor (rendered)} & \multicolumn{3}{c}{\dataset outdoor (rendered)} \\
    \cmidrule(lr){3-5}\cmidrule(lr){6-8}\cmidrule(lr){9-11}
    & & Frame$\downarrow$ & Seq.$\downarrow$ & ATE$\downarrow$ & Frame$\downarrow$ & Seq.$\downarrow$ & ATE$\downarrow$ & Frame$\downarrow$ & Seq.$\downarrow$ & ATE$\downarrow$ \\
    \midrule
    \multirow{3}{*}{\rotatebox[origin=c]{90}{\footnotesize Offline}} & Wat3R~\cite{wat3r} & 0.191 & 0.199 & 0.082 & 0.178 & 0.167 & 0.369 & 0.040 & 0.153 & 1.282 \\
    & $\pi^3$~\cite{wang2025pi} & 0.181 & 0.183 & 0.067 & 0.081 & 0.271 & 0.304 & 0.036 & 0.160 & 1.212 \\
    & VGGT~\cite{wang2025vggt} & 0.230 & 0.294 & 0.102 & 0.253 & 1.248 & 0.557 & 0.046 & 0.189 & 1.384 \\
    \midrule
    \multirow{2}{*}{\rotatebox[origin=c]{90}{\footnotesize SLAM}} & \rule{0pt}{2.4ex}MASt3R-SLAM~\cite{murai2024_mast3rslam} & 0.173 & 0.252 & 0.200 & 0.092 & 0.334 & 0.305 & 0.046 & 0.204 & 1.819 \\
    & \rule[-1.1ex]{0pt}{1.1ex}WaterSplat-SLAM~\cite{wang2026watersplatslam} & -- & -- & -- & -- & -- & -- & -- & -- & -- \\
    \midrule
    \multirow{7}{*}{\rotatebox[origin=c]{90}{\footnotesize Streaming}} & CUT3R~\cite{wang2025continuous} & 0.242 & 0.389 & 0.198 & 0.235 & 0.463 & 1.196 & 0.059 & 0.414 & 2.460 \\
    & TTT3R~\cite{chen2025ttt3r} & 0.202 & 0.237 & 0.185 & 0.169 & 0.474 & 0.737 & 0.057 & 0.259 & 2.234 \\
    & StreamVGGT~\cite{streamVGGT} & \second{0.177} & 0.328 & \second{0.137} & 0.137 & 0.319 & 0.595 & 0.044 & 0.312 & \second{1.523} \\
    & STream3R~\cite{stream3r2025} & 0.224 & 0.317 & \first{0.103} & \second{0.101} & 0.300 & \second{0.555} & 0.044 & \second{0.186} & 1.602 \\
    & LongStream~\cite{cheng2026longstream} & 0.184 & \second{0.207} & 0.162 & 0.356 & \second{0.264} & 0.578 & 0.053 & 0.262 & 1.816 \\
    & HorizonStream~\cite{cheng2026horizonstream} & 0.234 & 0.338 & 0.169 & 0.145 & 0.307 & 0.565 & \second{0.039} & 0.273 & 1.614 \\
    \cmidrule(l){2-11}
    & \textbf{\method (Ours)} & \first{0.145} & \first{0.180} & 0.151 & \first{0.094} & \first{0.199} & \first{0.355} & \first{0.032} & \first{0.129} & \first{1.377} \\
    \bottomrule
  \end{tabularx}
  \caption{\textbf{Comparison in turbid water on SOTRUE and \dataset.}
    Results are averaged over the six turbidity levels of SOTRUE and over the three turbidity levels of blue, green, and yellow water of \dataset.
    On the outdoor scenes, depth is evaluated within the visibility range.
    -- means that the system crashes on some of the sequences, so that no average can be computed.
    Notation as in \cref{tab:main}.}
  \label{tab:turbid}
\end{table*}

\paragraph{Datasets.}
We evaluate on three real underwater benchmarks, none of which is used for training.
FLSea-VI~\cite{flsea} contains 12 long forward-looking sequences with reference depth maps, 4 recorded in the Mediterranean (Canyons) and 8 in the Red Sea, which we report separately.
We use up to 1,500 frames of each sequence.
Since camera poses are not provided, trajectories reconstructed with COLMAP~\cite{schoenberger2016sfm} and scaled to meters with the reference depth serve as the pose reference.
SOTRUE~\cite{sotrue} records the same robot-arm trajectory in a tank at six turbidity levels (0, 2, 5, 7, 10, and 13 NTU) with a grayscale camera.
Since the trajectory repeats, the stereo depth in clear water serves as the depth reference at every level, and the arm provides the reference poses.
We use trial~2 for validation and report all results on trial~1.
Water3D~\cite{wat3r} contains 42 underwater scenes and is evaluated with its official 20-view point-cloud protocol.
For turbid water, we additionally evaluate on the rendered evaluation scenes of \dataset (\cref{sec:method:train}).

\paragraph{Metrics.}
For depth, we report the absolute relative error under two alignments.
The per-frame depth error aligns each frame to the reference with its own scale, and the sequence-level depth error uses a single scale for the whole sequence.
For camera poses, we report the absolute trajectory error (ATE) in meters after Sim(3) alignment.
On Water3D, we report the mean and median point-cloud error.
FPS is measured on a single NVIDIA RTX 4090 GPU.

\paragraph{Baselines.}
We compare with six streaming feedforward models (CUT3R~\cite{wang2025continuous}, TTT3R~\cite{chen2025ttt3r}, StreamVGGT~\cite{streamVGGT}, STream3R~\cite{stream3r2025}, LongStream~\cite{cheng2026longstream}, and HorizonStream~\cite{cheng2026horizonstream}), two online SLAM systems (MASt3R-SLAM~\cite{murai2024_mast3rslam} and WaterSplat-SLAM~\cite{wang2026watersplatslam}), and three offline feedforward models (Wat3R~\cite{wat3r}, $\pi^3$~\cite{wang2025pi}, and VGGT~\cite{wang2025vggt}).
All methods use their official weights and inference settings and receive the same frames.

\paragraph{Implementation details.}
Starting from the released weights of our backbone, HorizonStream~\cite{cheng2026horizonstream}, we train the denoiser, the gate, and the depth head, and fine-tune them jointly with LoRA adapters~\cite{hu2022lora} on layers $4$ to $23$ of the backbone.
Scale relay requires no training.
Training schedules, hyperparameters, and details of the baselines are given in the supplementary material (\cref{sec:supp:implementation}).

\begin{table}[t]
  \centering
  \resizebox{\linewidth}{!}{%
    \begin{tabular}{ccccccccc}
      \toprule
      & & & \multicolumn{2}{c}{FLSea-VI} & \multicolumn{2}{c}{SOTRUE} & \multicolumn{2}{c}{Water3D} \\
      \cmidrule(lr){4-5}\cmidrule(lr){6-7}\cmidrule(lr){8-9}
      FR & SR & OF & Frame & Seq. & Frame & Seq. & Mean & Med. \\
      \midrule
      \checkmark & \checkmark & \checkmark & 0.072 & 0.171 & 0.145 & 0.180 & 0.576 & 0.223 \\
      & \checkmark & \checkmark & 0.073 & 0.173 & 0.220 & 0.263 & 0.574 & 0.223 \\
      \checkmark &  & \checkmark & 0.072 & 0.280 & 0.145 & 0.202 & 0.650 & 0.291 \\
      \checkmark & \checkmark &  & \textcolor{gray}{0.072} & \textcolor{gray}{0.171} & \textcolor{gray}{0.145} & \textcolor{gray}{0.180} & 0.744 & 0.495 \\
      &  & \checkmark & 0.073 & 0.287 & 0.220 & 0.306 & 0.654 & 0.297 \\
      \midrule
      \multicolumn{3}{l}{Backbone} & 0.077 & 0.304 & 0.234 & 0.338 & 1.114 & 0.544 \\
      \bottomrule
  \end{tabular}}
  \caption{\textbf{Ablation study.}
    Each component is disabled at inference with the weights unchanged.
    FR, SR, and OF denote feature restoration, scale relay, and open-water filtering.
    FLSea-VI is averaged over its 12 sequences and SOTRUE over its six levels.
    Without OF, the confidence is replaced by a constant; the depth errors on FLSea-VI and SOTRUE do not use it and equal those of the full model (gray).}
  \label{tab:ablation}
\end{table}

\subsection{Comparison with existing methods}
\label{sec:exp:main}

\paragraph{Depth.}
On FLSea-VI (\cref{tab:main}), \method achieves the lowest sequence-level depth error among all compared methods at both sites, including the offline models, and reduces the error of its backbone by 50\% on Canyons (from 0.340 to 0.169) and by 40\% on Red Sea (from 0.286 to 0.171).
Over all 12 sequences, its error is 0.171, compared with 0.249 for LongStream and 0.219 for the best offline model, $\pi^3$.
The per-frame depth error is close to that of the best streaming baseline (0.084 vs.\ 0.082 and 0.066 vs.\ 0.063), so the gain comes from scale consistency over the sequence rather than from single-frame depth.

\paragraph{Camera pose.}
On Canyons, \method has the lowest trajectory error among all compared methods (0.480\,m, compared with 0.593\,m for its backbone and 0.616\,m for the best offline model, $\pi^3$), and on Red Sea its error (1.589\,m) is within 0.02\,m of the best online method.
On the Water3D scene in \cref{fig:trajectory} (bottom row), \method also has the lowest trajectory error.

\paragraph{Point cloud.}
On Water3D, \method has the lowest mean error among the online methods (0.576, compared with 0.808 for STream3R) and a median error close to the best (0.223 vs.\ 0.214).
In \cref{fig:qualitative}, the reconstructions of HorizonStream and STream3R spread out on the long sequence of FLSea-VI and that of CUT3R collapses, while \method keeps the elongated structure of the reference.
On the first Water3D scene, HorizonStream and CUT3R produce large sheets of additional points around the scene, whereas the reconstruction of \method stays compact.

\paragraph{Speed.}
\method runs at 11.9 FPS, the highest frame rate among the streaming methods.

\subsection{Robustness to turbidity}
\label{sec:exp:turbid}

\Cref{tab:turbid} reports the results in turbid water, on the real recordings of SOTRUE and on the rendered evaluation scenes of \dataset.
On SOTRUE, \method achieves the lowest per-frame and sequence-level depth errors among all methods (0.145 and 0.180, compared with 0.173 for MASt3R-SLAM and 0.183 for $\pi^3$), and it reduces the trajectory error of its backbone from 0.169\,m to 0.151\,m.
On \dataset, \method achieves the lowest errors among the streaming methods in all three metrics, on both the indoor and the outdoor scenes.
On the indoor scenes, its sequence-level depth error and trajectory error are 25\% and 36\% lower than the best results of the streaming baselines (0.199 vs.\ 0.264 and 0.355\,m vs.\ 0.555\,m), and on the outdoor scenes, its depth errors (0.032 and 0.129) are also lower than those of the offline models.
On two \dataset sequences at the highest turbidity level (\cref{fig:trajectory}, rows 1 and 2), the five streaming baselines shown drift away from the reference, with trajectory errors between 0.59\,m and 1.66\,m, whereas \method follows it with errors of 0.19\,m and 0.42\,m.

Broken down by turbidity level (supplementary material, \cref{sec:supp:turbidity}), the per-frame depth error of every streaming baseline on SOTRUE rises sharply at some level, to a maximum between 0.287 (LongStream) and 0.559 (the backbone, at 10 NTU), whereas that of \method stays at or below 0.210 at all six levels.
The gate weight of the feature restoration module rises from 0.30 in clear water to 0.99 at 7 and 10 NTU, so the restoration is applied more strongly as the water becomes more turbid.
By comparison, applying underwater image enhancement to the input before reconstruction does not consistently improve existing reconstruction models (supplementary material, \cref{sec:supp:enhancement}).

\subsection{Ablation study}
\label{sec:exp:ablation}

\Cref{tab:ablation} disables the components of \method at inference and lists the released backbone for reference.

\paragraph{Feature restoration.}
Feature restoration reduces the per-frame depth error on SOTRUE by 34\% (from 0.220 to 0.145) and the sequence-level depth error by 32\% (from 0.263 to 0.180), while the results on FLSea-VI and Water3D, which are recorded in clearer water, are preserved.

\paragraph{Scale relay.}
Scale relay reduces the sequence-level depth error on FLSea-VI by 39\% (from 0.280 to 0.171) and the mean error on Water3D by 11\% (from 0.650 to 0.576), while the per-frame depth errors are unchanged, since it only rescales the chunks.

\paragraph{Open-water filtering.}
With 95\% of the surface pixels kept on FLSea-VI, our confidence removes 76\% of the pixels without reference depth, which are mostly open water, compared with 52\% for the backbone.
Replacing the confidence with a constant raises the mean error on Water3D from 0.576 to 0.744, since the protocol selects the points for alignment by confidence.

\paragraph{Training on underwater data.}
With feature restoration and scale relay both disabled, \method differs from the released backbone only by its training on our paired underwater data with the open-water supervision.
This training alone lowers the errors on all three benchmarks, most visibly on Water3D (from 1.114 to 0.654).

\section{Conclusion}
\label{sec:conclusion}

We presented \method, a feedforward streaming model for 3D geometry reconstruction in underwater environments.
It restores water-degraded features with a gated restoration module, maintains scale consistency across video chunks with the training-free scale relay, and filters open-water regions by assigning them low confidence.
On real underwater benchmarks, \method achieves the lowest sequence-level depth error among the compared methods on FLSea-VI and the lowest mean point-cloud error among the online methods on Water3D, while running at the highest frame rate among the streaming methods (11.9 FPS).
In turbid water, on SOTRUE and \dataset, it achieves the lowest depth errors among the streaming methods.

\clearpage
{
  \small
  \setlength{\bibsep}{0pt}
  \linespread{0.97}\selectfont
  \bibliographystyle{ieeenat_fullname}
  \bibliography{main}
}

\clearpage
\maketitlesupplementary
\appendix
\setcounter{figure}{0}
\setcounter{table}{0}
\setcounter{equation}{0}
\renewcommand{\thefigure}{S\arabic{figure}}
\renewcommand{\thetable}{S\arabic{table}}
\renewcommand{\theequation}{S\arabic{equation}}
\renewcommand{\theHfigure}{S\arabic{figure}}
\renewcommand{\theHtable}{S\arabic{table}}
\renewcommand{\theHequation}{S\arabic{equation}}
\setlength{\dbltextfloatsep}{12pt plus 2pt minus 2pt}
\setlength{\textfloatsep}{12pt plus 2pt minus 2pt}

This supplementary material provides implementation details (\cref{sec:supp:implementation}), the results at each turbidity level of SOTRUE (\cref{sec:supp:turbidity}), the experiment on underwater image enhancement before reconstruction (\cref{sec:supp:enhancement}), details of \dataset (\cref{sec:supp:dataset}), further results on \dataset (\cref{sec:supp:turbid3d}), the results on every sequence of FLSea-VI (\cref{sec:supp:flsea}), camera trajectories (\cref{sec:supp:trajectories}), depth maps (\cref{sec:supp:depth}), point clouds (\cref{sec:supp:clouds}), and further examples of the three modules (\cref{sec:supp:modules}). A video is also described in \cref{sec:supp:video}.

\section{Implementation details}
\label{sec:supp:implementation}

\paragraph{Model.}
The backbone is HorizonStream~\cite{cheng2026horizonstream} with its released weights.
The denoiser has 6 transformer blocks with an embedding dimension of 512 and 27.3\,M parameters, and it operates on the patch tokens of layer 8.
The gate is a 2-layer MLP on the $4 \times 1024$ channel statistics.
The LoRA adapters~\cite{hu2022lora} have rank 16 and are merged into the weights of the backbone for inference.

\paragraph{Training.}
Training has three stages.
In the first stage, the backbone is frozen and three components are trained separately:
the denoiser with $\mathcal{L}_{\mathrm{rest}}$ for 1,500 steps, the gate on the closed-form targets $w_t^{*}$, and the depth head with $\mathcal{L}_{\mathrm{conf}}$ on clips with ground-truth depth for 1,500 steps.
In the second stage, we fine-tune the model jointly on windows of 31 frames, that is, a first chunk of 10 frames and one chunk of 21 frames, so that the state is carried across a chunk boundary as at test time.
The trained parameters are the LoRA adapters on layers 4 to 23 of the backbone, the denoiser, the gate, the depth head, the scale head, and a small head that predicts a per-chunk log factor for the camera translations.
This stage runs for 1,000 steps with three windows per step and learning rates of $10^{-4}$ for the adapters and $10^{-5}$ for the heads.
70\% of the windows are simulated clips with ground truth and 30\% are real underwater windows without labels, for which the predictions of the frozen first-stage model on the clean window serve as targets.
Synthetic water is applied to a window with a probability of 0.8.
In the third stage, the rest of the model is frozen and only the denoiser is trained further on the paired data, including the rendered pairs of \dataset: 3,000 steps with $\mathcal{L}_{\mathrm{rest}}$ on the colored water, 2,000 steps with the grayscale tank renders added, and 800 steps with $\mathcal{L}_{\mathrm{rest}} + \mathcal{L}_{\mathrm{geo}}$.
We use AdamW with a peak learning rate of $10^{-4}$ ($5 \times 10^{-5}$ for the last 800 steps), a linear warm-up, and cosine decay.
The gate is then fitted again to the final denoiser for 30 epochs.

\paragraph{Hyperparameters.}
For the restoration losses, $\lambda_{\cos}{=}0.1$ and $\lambda_{s}{=}20$.
For scale relay, $\alpha{=}0.3$, $\theta{=}0.012$, $\kappa{=}0.001$, and $\lambda{=}0.1$.
For the confidence loss, $\tau{=}{-}1.6$ and $(\lambda_{\mathrm{surf}}, \lambda_{\mathrm{water}}, \lambda_{\mathrm{smooth}}) = (0.3, 1.0, 0.05)$.
All design choices and the final denoiser are selected on validation data only, namely held-out sequences of FLSea-Stereo and TartanAir, one held-out Replica scene, and trial~2 of SOTRUE.

\paragraph{Baselines.}
MASt3R-SLAM runs without calibration, and WaterSplat-SLAM is given the camera intrinsics.
StreamVGGT and STream3R, whose caches grow with the sequence length, and the offline models are run on windows of 48 frames that share 8 frames.

\section{Results at each turbidity level of SOTRUE}
\label{sec:supp:turbidity}

\begin{figure}[t]
  \centering
  \includegraphics[width=\linewidth]{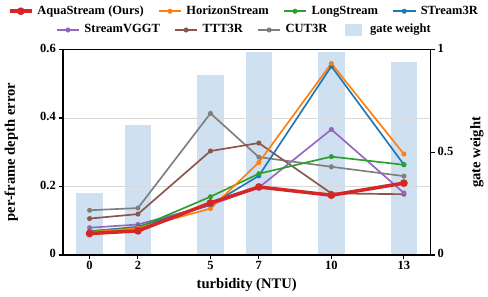}
  \caption{\textbf{Per-frame depth error on SOTRUE at each turbidity level.}
    Each curve is one streaming method. The bars show the mean gate weight of \method at each level (right axis).}
  \label{fig:supp:turbidity}
\end{figure}

\Cref{fig:supp:turbidity} and \cref{tab:supp:sotrue} break the results on SOTRUE down by turbidity level.
At 0 and 2 NTU, \method has the lowest per-frame depth error among the streaming methods.
From 5 NTU on, the error of every streaming baseline rises sharply at some level, whereas that of \method stays at or below 0.210.
At 10 NTU, its per-frame and sequence-level depth errors (0.175 and 0.197) are the lowest among the streaming methods and less than a third of those of its backbone (0.559 and 0.658).
The gate weight follows the turbidity: its mean is 0.30 at 0 NTU, 0.63 at 2 NTU, 0.88 at 5 NTU, and at least 0.94 from 7 NTU on.

\begin{table*}[t]
  \centering
  \resizebox{\textwidth}{!}{%
    \begin{tabular}{c@{\hspace{6pt}}l*{18}{c}}
      \toprule
      & & \multicolumn{6}{c}{Per-frame depth error$\downarrow$} & \multicolumn{6}{c}{Sequence-level depth error$\downarrow$} & \multicolumn{6}{c}{ATE (m)$\downarrow$} \\
      \cmidrule(lr){3-8}\cmidrule(lr){9-14}\cmidrule(lr){15-20}
      & Turbidity (NTU) & 0 & 2 & 5 & 7 & 10 & 13 & 0 & 2 & 5 & 7 & 10 & 13 & 0 & 2 & 5 & 7 & 10 & 13 \\
      \midrule
      \multirow{3}{*}{\rotatebox[origin=c]{90}{\footnotesize Offline}} & Wat3R~\cite{wat3r} & 0.066 & 0.073 & 0.150 & 0.263 & 0.284 & 0.313 & 0.070 & 0.078 & 0.158 & 0.272 & 0.286 & 0.327 & 0.021 & 0.024 & 0.049 & 0.078 & 0.123 & 0.197 \\
      & $\pi^3$~\cite{wang2025pi} & 0.062 & 0.064 & 0.130 & 0.192 & 0.293 & 0.342 & 0.064 & 0.068 & 0.134 & 0.200 & 0.288 & 0.348 & 0.011 & 0.021 & 0.043 & 0.054 & 0.115 & 0.155 \\
      & VGGT~\cite{wang2025vggt} & 0.079 & 0.086 & 0.147 & 0.207 & 0.581 & 0.280 & 0.108 & 0.131 & 0.203 & 0.219 & 0.587 & 0.515 & 0.042 & 0.063 & 0.076 & 0.107 & 0.096 & 0.229 \\
      \midrule
      \multirow{2}{*}{\rotatebox[origin=c]{90}{\footnotesize SLAM}} & \rule{0pt}{2.4ex}MASt3R-SLAM~\cite{murai2024_mast3rslam} & 0.065 & 0.134 & 0.197 & 0.265 & 0.185 & 0.190 & 0.070 & 0.234 & 0.238 & 0.420 & 0.332 & 0.218 & 0.020 & 0.165 & 0.237 & 0.259 & 0.268 & 0.251 \\
      & \rule[-1.1ex]{0pt}{1.1ex}WaterSplat-SLAM~\cite{wang2026watersplatslam} & 0.052 & 0.085 & -- & -- & 0.185 & -- & 0.063 & 0.094 & -- & -- & 0.314 & -- & 0.013 & 0.034 & -- & -- & 0.264 & -- \\
      \midrule
      \multirow{7}{*}{\rotatebox[origin=c]{90}{\footnotesize Streaming}} & CUT3R~\cite{wang2025continuous} & 0.131 & 0.137 & 0.414 & 0.286 & 0.258 & 0.230 & 0.161 & 0.288 & 0.443 & 0.420 & 0.359 & 0.659 & 0.156 & 0.173 & 0.202 & 0.257 & 0.232 & \first{0.165} \\
      & TTT3R~\cite{chen2025ttt3r} & 0.106 & 0.119 & 0.304 & 0.327 & \second{0.180} & \first{0.177} & 0.116 & 0.150 & 0.363 & 0.379 & \second{0.214} & \first{0.199} & 0.103 & 0.112 & 0.223 & 0.186 & 0.250 & 0.238 \\
      & StreamVGGT~\cite{streamVGGT} & 0.080 & 0.089 & \second{0.146} & \first{0.197} & 0.366 & \second{0.181} & 0.198 & 0.183 & \first{0.178} & \second{0.210} & 0.594 & 0.606 & \second{0.073} & 0.073 & \second{0.116} & 0.137 & \second{0.181} & 0.243 \\
      & STream3R~\cite{stream3r2025} & 0.069 & 0.082 & \second{0.146} & 0.231 & 0.551 & 0.264 & 0.107 & \first{0.090} & 0.253 & 0.339 & 0.573 & 0.538 & \first{0.029} & \first{0.042} & \first{0.073} & \first{0.096} & \first{0.136} & 0.243 \\
      & LongStream~\cite{cheng2026longstream} & 0.069 & 0.080 & 0.170 & 0.237 & 0.287 & 0.263 & \first{0.087} & 0.102 & \second{0.192} & 0.247 & 0.312 & 0.301 & 0.086 & 0.113 & 0.141 & 0.156 & 0.221 & 0.256 \\
      & HorizonStream~\cite{cheng2026horizonstream} & \second{0.067} & \second{0.078} & \first{0.136} & 0.270 & 0.559 & 0.295 & \second{0.094} & 0.104 & \second{0.192} & 0.371 & 0.658 & 0.607 & 0.088 & 0.088 & 0.148 & 0.224 & 0.238 & \second{0.224} \\
      \cmidrule(l){2-20}
      & \textbf{\method (Ours)} & \first{0.063} & \first{0.070} & 0.152 & \second{0.199} & \first{0.175} & 0.210 & 0.105 & \second{0.099} & 0.220 & \first{0.207} & \first{0.197} & \second{0.253} & 0.086 & \second{0.066} & 0.163 & \second{0.129} & 0.217 & 0.247 \\
      \bottomrule
  \end{tabular}}
  \caption{\textbf{Results at each turbidity level of SOTRUE.}
    A dash means that the system fails at that level.
    Among the streaming methods, the best and second-best results are highlighted in dark and light green.}
  \label{tab:supp:sotrue}
\end{table*}

\section{Underwater image enhancement before reconstruction}
\label{sec:supp:enhancement}

\begin{figure*}[p]
  \centering
  \includegraphics[width=\textwidth]{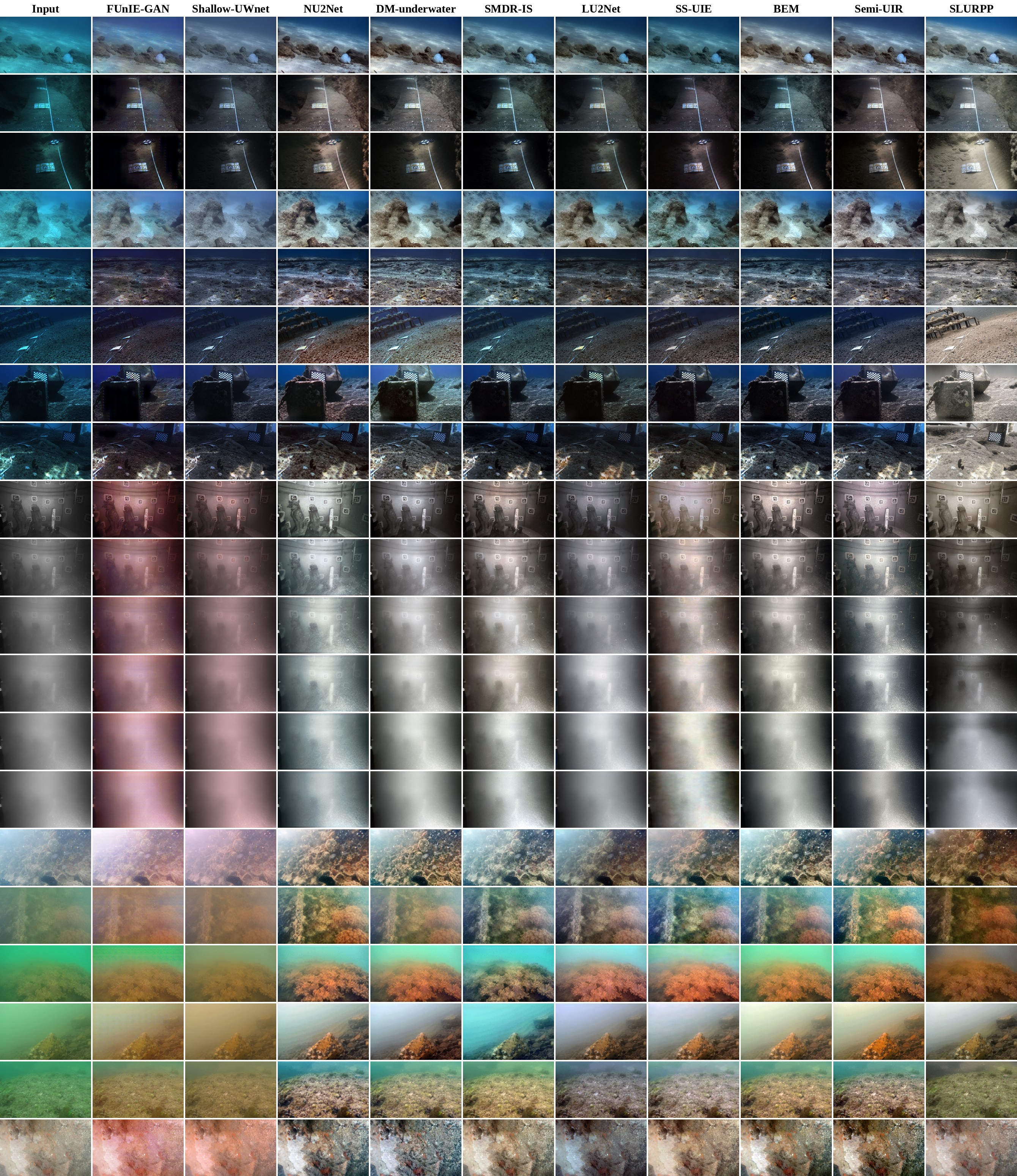}
  \caption{\textbf{Frames after underwater image enhancement.}
    Each column is one enhancement method.
    Rows 1 to 8: FLSea-VI. Rows 9 to 14: SOTRUE at 0, 2, 5, 7, 10, and 13 NTU. Rows 15 to 20: Water3D.}
  \label{fig:supp:enhancement}
\end{figure*}

A common way to handle underwater degradation is to enhance the images first and then run an existing reconstruction model on the enhanced frames.
We evaluate this strategy with ten enhancement methods:
FUnIE-GAN~\cite{islam2020fast}, Shallow-UWnet~\cite{naik2021shallowuwnet}, NU$^2$Net~\cite{guo2023underwater}, DM-underwater~\cite{tang2023underwater}, SMDR-IS~\cite{zhang2024synergistic}, LU2Net~\cite{yang2024lu2net}, SS-UIE~\cite{peng2025adaptive}, BEM~\cite{huang2026bayesian}, Semi-UIR~\cite{huang2023contrastive}, and SLURPP~\cite{wu2025single}.
Every method is applied with its released weights to the frames of FLSea-VI, SOTRUE, and Water3D (\cref{fig:supp:enhancement}), and five reconstruction models are then run on the original and on the enhanced frames: CUT3R, STream3R, HorizonStream, VGGT, and $\pi^3$.
The metrics are those of the paper.
In this experiment, the sequences of FLSea-VI are used at their full length and the two offline models are run on 120 uniformly sampled frames of each sequence, so the numbers are compared within \cref{tab:supp:enhancement} only.

\Cref{tab:supp:enhancement} shows that enhancement before reconstruction does not consistently improve the reconstruction.
On SOTRUE, the trajectory error of STream3R, VGGT, and $\pi^3$ increases with every one of the ten methods.
On Water3D, all ten methods increase the point-cloud error of CUT3R.
On FLSea-VI, the sequence-level depth error of STream3R increases with all ten methods.
Where an enhancement method helps one model, it does not help the others: SLURPP gives the lowest per-frame depth error for three models on FLSea-VI but raises the sequence-level depth error of HorizonStream from 0.305 to 0.520, and no method is the best choice across models and datasets.

\begin{table*}[t]
  \centering
  \footnotesize
  \setlength{\tabcolsep}{4pt}
  \resizebox{0.485\textwidth}{!}{%
    \begin{tabular}{l*{5}{c}}
      \toprule
      \multicolumn{6}{c}{FLSea-VI, per-frame depth error} \\
      \midrule
      & CUT3R & STream3R & HorizonStream & VGGT & $\pi^3$ \\
      \midrule
      No enhancement & 0.139 & 0.082 & 0.078 & 0.073 & 0.059 \\
      \midrule
      FUnIE-GAN & 0.133 & 0.089 & 0.081 & 0.108 & 0.063 \\
      Shallow-UWnet & 0.156 & 0.080 & \textbf{0.069} & \textbf{0.070} & \textbf{0.058} \\
      NU$^2$Net & 0.161 & 0.084 & 0.073 & 0.084 & 0.061 \\
      DM-underwater & 0.139 & 0.085 & 0.081 & 0.085 & 0.063 \\
      SMDR-IS & 0.142 & 0.085 & 0.079 & 0.080 & 0.061 \\
      LU2Net & 0.144 & 0.086 & 0.077 & 0.088 & 0.061 \\
      SS-UIE & 0.136 & 0.097 & 0.076 & 0.103 & 0.060 \\
      BEM & 0.142 & 0.084 & 0.077 & 0.081 & 0.061 \\
      Semi-UIR & 0.144 & 0.088 & 0.081 & 0.088 & 0.063 \\
      SLURPP & \textbf{0.117} & \textbf{0.079} & 0.075 & 0.076 & \textbf{0.058} \\
      \midrule
      Worse than no enhancement & 7 of 10 & 8 of 10 & 4 of 10 & 9 of 10 & 8 of 10 \\
      \bottomrule
  \end{tabular}}
  \hfill
  \resizebox{0.485\textwidth}{!}{%
    \begin{tabular}{l*{5}{c}}
      \toprule
      \multicolumn{6}{c}{FLSea-VI, sequence-level depth error} \\
      \midrule
      & CUT3R & STream3R & HorizonStream & VGGT & $\pi^3$ \\
      \midrule
      No enhancement & 0.488 & \textbf{0.222} & 0.305 & 0.183 & 0.123 \\
      \midrule
      FUnIE-GAN & 0.465 & 0.261 & 0.364 & 0.237 & 0.129 \\
      Shallow-UWnet & 0.514 & 0.227 & 0.294 & \textbf{0.161} & \textbf{0.111} \\
      NU$^2$Net & 0.425 & 0.232 & 0.402 & 0.186 & 0.127 \\
      DM-underwater & 0.439 & 0.226 & 0.331 & 0.196 & 0.126 \\
      SMDR-IS & 0.454 & 0.224 & 0.315 & 0.197 & 0.128 \\
      LU2Net & 0.451 & 0.229 & 0.300 & 0.185 & 0.119 \\
      SS-UIE & \textbf{0.418} & 0.251 & 0.567 & 0.199 & 0.118 \\
      BEM & 0.431 & 0.225 & 0.297 & 0.186 & 0.124 \\
      Semi-UIR & 0.475 & 0.239 & \textbf{0.291} & 0.190 & 0.122 \\
      SLURPP & 0.488 & 0.227 & 0.520 & 0.174 & 0.132 \\
      \midrule
      Worse than no enhancement & 1 of 10 & 10 of 10 & 6 of 10 & 8 of 10 & 6 of 10 \\
      \bottomrule
  \end{tabular}}

  \vspace{8pt}

  \resizebox{0.485\textwidth}{!}{%
    \begin{tabular}{l*{5}{c}}
      \toprule
      \multicolumn{6}{c}{SOTRUE, ATE (m)} \\
      \midrule
      & CUT3R & STream3R & HorizonStream & VGGT & $\pi^3$ \\
      \midrule
      No enhancement & 0.191 & \textbf{0.227} & 0.174 & \textbf{0.165} & \textbf{0.099} \\
      \midrule
      FUnIE-GAN & 0.204 & 0.253 & 0.177 & 0.190 & 0.167 \\
      Shallow-UWnet & 0.210 & 0.242 & 0.165 & 0.207 & 0.142 \\
      NU$^2$Net & 0.225 & 0.256 & 0.206 & 0.212 & 0.161 \\
      DM-underwater & \textbf{0.186} & 0.245 & 0.161 & 0.180 & 0.125 \\
      SMDR-IS & 0.198 & 0.248 & 0.171 & 0.185 & 0.122 \\
      LU2Net & 0.187 & 0.240 & 0.189 & 0.174 & 0.108 \\
      SS-UIE & 0.212 & 0.254 & 0.176 & 0.198 & 0.167 \\
      BEM & 0.217 & 0.242 & \textbf{0.153} & 0.179 & 0.123 \\
      Semi-UIR & 0.187 & 0.241 & 0.200 & 0.205 & 0.143 \\
      SLURPP & 0.189 & 0.258 & 0.194 & 0.212 & 0.145 \\
      \midrule
      Worse than no enhancement & 6 of 10 & 10 of 10 & 6 of 10 & 10 of 10 & 10 of 10 \\
      \bottomrule
  \end{tabular}}
  \hfill
  \resizebox{0.485\textwidth}{!}{%
    \begin{tabular}{l*{5}{c}}
      \toprule
      \multicolumn{6}{c}{Water3D, mean point-cloud error} \\
      \midrule
      & CUT3R & STream3R & HorizonStream & VGGT & $\pi^3$ \\
      \midrule
      No enhancement & \textbf{1.253} & 0.724 & 1.086 & 0.673 & 0.507 \\
      \midrule
      FUnIE-GAN & 1.475 & 0.844 & 0.891 & 0.936 & 0.517 \\
      Shallow-UWnet & 1.311 & \textbf{0.709} & 1.204 & 0.664 & 0.546 \\
      NU$^2$Net & 1.532 & 0.816 & \textbf{0.866} & 0.711 & 0.518 \\
      DM-underwater & 1.387 & 0.812 & 1.114 & \textbf{0.613} & 0.490 \\
      SMDR-IS & 1.402 & 0.795 & 0.988 & 0.713 & 0.507 \\
      LU2Net & 1.448 & 0.789 & 1.059 & 0.697 & 0.517 \\
      SS-UIE & 1.579 & 0.864 & 2.352 & 1.158 & 0.547 \\
      BEM & 1.368 & 0.791 & 1.024 & 0.636 & \textbf{0.489} \\
      Semi-UIR & 1.542 & 0.818 & 0.991 & 0.661 & 0.504 \\
      SLURPP & 1.535 & 0.723 & 1.035 & 0.818 & 0.506 \\
      \midrule
      Worse than no enhancement & 10 of 10 & 8 of 10 & 3 of 10 & 6 of 10 & 5 of 10 \\
      \bottomrule
  \end{tabular}}
  \caption{\textbf{Underwater image enhancement before reconstruction.}
    Each reconstruction model is run on the original frames and on the frames produced by ten enhancement methods.
    The best result of each column is in bold. The last row of each block counts the enhancement methods that make the result worse than without enhancement.}
  \label{tab:supp:enhancement}
\end{table*}

\section{Details of \dataset}
\label{sec:supp:dataset}

\paragraph{Rendering.}
\dataset is rendered with volumetric path tracing in Blender~\cite{blender}.
A scene is filled with a homogeneous medium whose absorption and scattering coefficients are set per color channel, and the same camera trajectory is rendered with and without the medium, which gives pairs of a clear and a turbid sequence with identical geometry, lighting, and camera poses.
The absorption follows the Jerlov water types~\cite{jerlov,solonenko2015iop}: type III for blue water, 3C for green water, and 9C for yellow water.
Scattering is modeled by particles with a Fournier--Forand phase function, and the three turbidity levels T1 to T3 correspond to particle scattering coefficients of 0.36, 0.6, and 1.0\,m$^{-1}$ in the green channel.
For the outdoor scenes, which are several times larger than the indoor scenes, the coefficients are scaled with the size of the scene.

\begin{figure*}[p]
  \centering
  \includegraphics[width=0.93\textwidth]{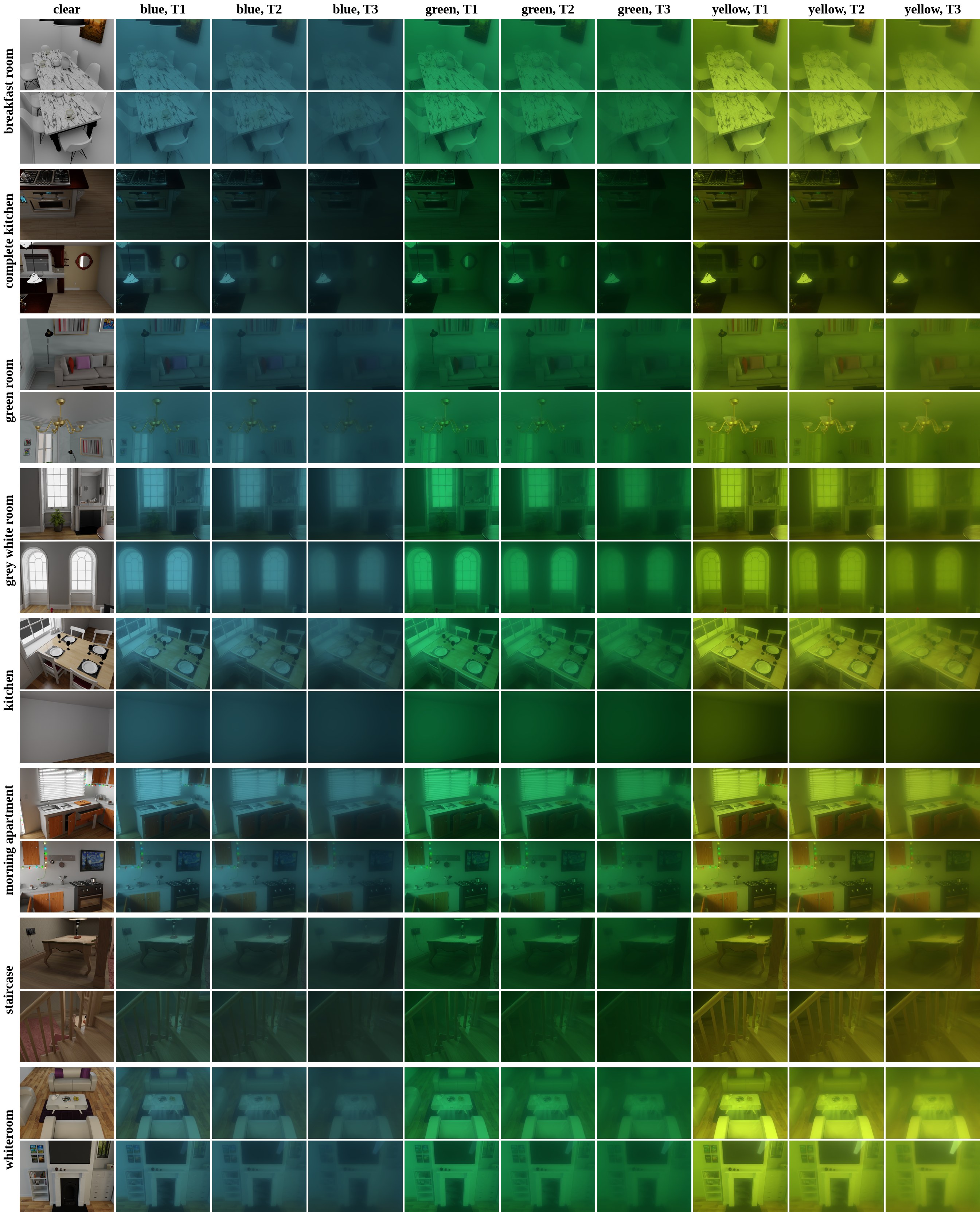}
  \caption{\textbf{Indoor evaluation scenes of \dataset.}
    Two frames of each scene without water and in blue, green, and yellow water at the three turbidity levels.}
  \label{fig:supp:indoor}
\end{figure*}

\begin{figure*}[p]
  \centering
  \includegraphics[width=\textwidth]{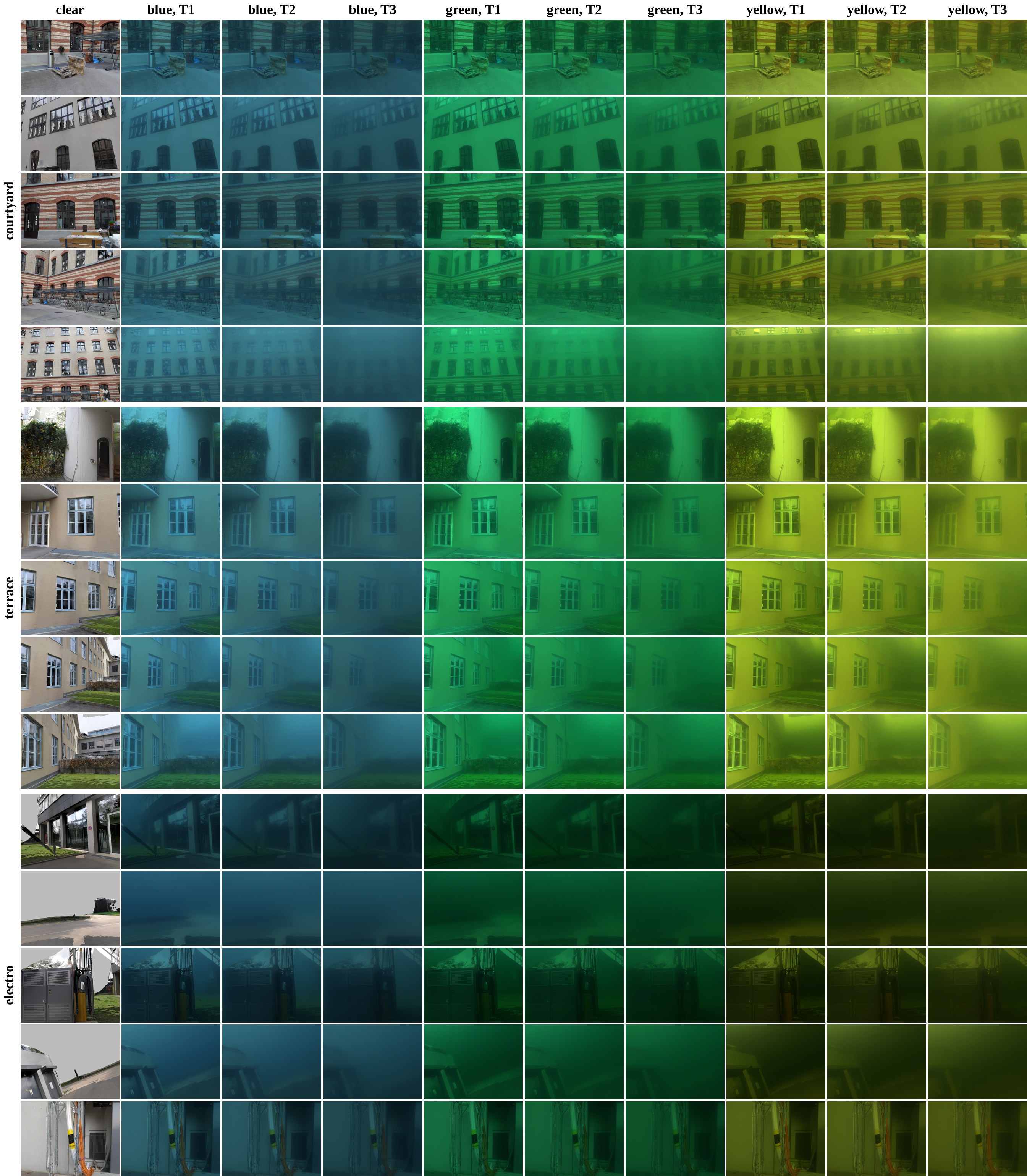}
  \caption{\textbf{Outdoor evaluation scenes of \dataset.}
    Five frames of each scene without water and in blue, green, and yellow water at the three turbidity levels.}
  \label{fig:supp:outdoor}
\end{figure*}

\paragraph{Evaluation scenes.}
The evaluation part consists of 8 indoor scenes of Neural RGB-D~\cite{nrgbd} and 3 outdoor scenes of ETH3D~\cite{eth3d}, none of which is used for training.
Each scene is rendered at $518 \times 392$ pixels without water and in the nine water conditions, and every condition is one sequence of all frames of the scene, which gives 99 sequences in water with 62,127 frames in total.
The depth of the clear render and its camera poses serve as the reference.
\Cref{tab:supp:scenes} lists the scenes with the visibility range of every condition, and \cref{fig:supp:indoor,fig:supp:outdoor} show frames of every scene in every condition.

\begin{table*}[t]
  \centering
  \small
  \begin{tabular}{llrr*{9}{c}}
    \toprule
    & & & & \multicolumn{9}{c}{Visibility range (m)} \\
    \cmidrule(lr){5-13}
    & & & Path & \multicolumn{3}{c}{Blue} & \multicolumn{3}{c}{Green} & \multicolumn{3}{c}{Yellow} \\
    \cmidrule(lr){5-7}\cmidrule(lr){8-10}\cmidrule(lr){11-13}
    & Scene & Frames & (m) & T1 & T2 & T3 & T1 & T2 & T3 & T1 & T2 & T3 \\
    \midrule
    \multirow{8}{*}{\rotatebox[origin=c]{90}{\footnotesize Indoor}} & breakfast room & 584 & 16.6 & 5.3 & 3.4 & 2.1 & 4.8 & 3.2 & 2.1 & 3.0 & 2.3 & 1.6 \\
    & complete kitchen & 606 & 24.6 & 5.3 & 3.4 & 2.1 & 4.8 & 3.2 & 2.1 & 3.0 & 2.3 & 1.6 \\
    & green room & 721 & 13.6 & 5.3 & 3.4 & 2.1 & 4.8 & 3.2 & 2.1 & 3.0 & 2.3 & 1.6 \\
    & grey white room & 747 & 15.2 & 5.3 & 3.4 & 2.1 & 4.8 & 3.2 & 2.1 & 3.0 & 2.3 & 1.6 \\
    & kitchen & 759 & 31.3 & 5.3 & 3.4 & 2.1 & 4.8 & 3.2 & 2.1 & 3.0 & 2.3 & 1.6 \\
    & morning apartment & 460 & 8.3 & 5.3 & 3.4 & 2.1 & 4.8 & 3.2 & 2.1 & 3.0 & 2.3 & 1.6 \\
    & staircase & 575 & 23.5 & 5.3 & 3.4 & 2.1 & 4.8 & 3.2 & 2.1 & 3.0 & 2.3 & 1.6 \\
    & whiteroom & 838 & 34.4 & 5.3 & 3.4 & 2.1 & 4.8 & 3.2 & 2.1 & 3.0 & 2.3 & 1.6 \\
    \midrule
    \multirow{3}{*}{\rotatebox[origin=c]{90}{\footnotesize Outdoor}} & courtyard & 595 & 51.6 & 23.1 & 14.7 & 9.1 & 21.2 & 14.1 & 9.0 & 13.2 & 10.1 & 7.2 \\
    & terrace & 418 & 25.3 & 14.2 & 9.0 & 5.6 & 13.0 & 8.7 & 5.5 & 8.1 & 6.2 & 4.4 \\
    & electro & 600 & 50.5 & 13.6 & 8.6 & 5.4 & 12.5 & 8.3 & 5.3 & 7.8 & 5.9 & 4.2 \\
    \bottomrule
  \end{tabular}
  \caption{\textbf{Evaluation scenes of \dataset.}
    Every condition of a scene is one sequence of all its frames.
    The visibility range is the distance at which the green channel of the direct signal has decayed to 10\%.}
  \label{tab:supp:scenes}
\end{table*}

\section{Further results on \dataset}
\label{sec:supp:turbid3d}

\begin{figure*}[t]
  \centering
  \includegraphics[width=\textwidth]{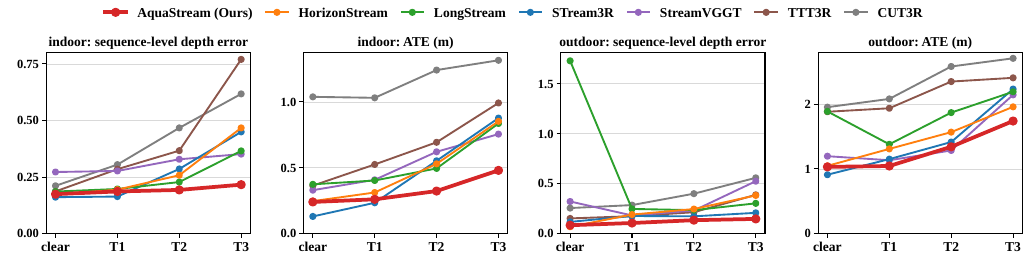}
  \caption{\textbf{Errors on \dataset against the turbidity level.}
    Sequence-level depth error and trajectory error on the indoor and outdoor scenes, without water and at T1 to T3.}
  \label{fig:supp:levels}
\end{figure*}

\Cref{tab:supp:levels} and \cref{fig:supp:levels} report the results on \dataset at each turbidity level.
On the indoor scenes, the sequence-level depth error of \method rises only from 0.174 without water to 0.216 at T3, whereas that of the streaming baselines rises to between 0.352 and 0.770.
From T2 on, \method has the lowest sequence-level depth error and the lowest trajectory error among the streaming methods on the indoor scenes, and on the outdoor scenes it has the lowest depth errors at all three levels.

\begin{table*}[t]
  \centering
  \small
  \begin{tabular}{l*{12}{c}}
    \toprule
    & \multicolumn{4}{c}{Per-frame depth error$\downarrow$} & \multicolumn{4}{c}{Sequence-level depth error$\downarrow$} & \multicolumn{4}{c}{ATE (m)$\downarrow$} \\
    \cmidrule(lr){2-5}\cmidrule(lr){6-9}\cmidrule(lr){10-13}
    Indoor scenes & clear & T1 & T2 & T3 & clear & T1 & T2 & T3 & clear & T1 & T2 & T3 \\
    \midrule
    MASt3R-SLAM~\cite{murai2024_mast3rslam} & -- & 0.063 & 0.084 & 0.128 & -- & 0.193 & 0.315 & 0.496 & -- & 0.141 & 0.290 & 0.483 \\
    \midrule
    CUT3R~\cite{wang2025continuous} & 0.047 & 0.090 & 0.305 & 0.312 & 0.211 & 0.305 & 0.467 & 0.618 & 1.039 & 1.031 & 1.242 & 1.316 \\
    TTT3R~\cite{chen2025ttt3r} & 0.044 & 0.081 & 0.159 & 0.265 & 0.187 & 0.285 & 0.367 & 0.770 & 0.364 & 0.525 & 0.694 & 0.992 \\
    StreamVGGT~\cite{streamVGGT} & \first{0.026} & 0.076 & 0.143 & 0.191 & 0.272 & 0.277 & 0.329 & \second{0.352} & 0.330 & 0.408 & 0.621 & \second{0.756} \\
    STream3R~\cite{stream3r2025} & 0.039 & \second{0.042} & \second{0.108} & \first{0.154} & \first{0.161} & \first{0.164} & 0.286 & 0.450 & \first{0.131} & \first{0.234} & 0.553 & 0.877 \\
    LongStream~\cite{cheng2026longstream} & 0.035 & 0.532 & 0.273 & 0.261 & 0.186 & 0.197 & \second{0.228} & 0.366 & 0.374 & 0.403 & \second{0.495} & 0.836 \\
    HorizonStream~\cite{cheng2026horizonstream} & \first{0.026} & 0.098 & 0.113 & 0.224 & \second{0.172} & 0.194 & 0.258 & 0.467 & 0.247 & 0.312 & 0.530 & 0.853 \\
    \midrule
    \textbf{\method (Ours)} & \second{0.027} & \first{0.034} & \first{0.090} & \second{0.159} & 0.174 & \second{0.186} & \first{0.193} & \first{0.216} & \second{0.241} & \second{0.261} & \first{0.323} & \first{0.480} \\
    \bottomrule
  \end{tabular}

  \vspace{6pt}

  \begin{tabular}{l*{12}{c}}
    \toprule
    & \multicolumn{4}{c}{Per-frame depth error$\downarrow$} & \multicolumn{4}{c}{Sequence-level depth error$\downarrow$} & \multicolumn{4}{c}{ATE (m)$\downarrow$} \\
    \cmidrule(lr){2-5}\cmidrule(lr){6-9}\cmidrule(lr){10-13}
    Outdoor scenes & clear & T1 & T2 & T3 & clear & T1 & T2 & T3 & clear & T1 & T2 & T3 \\
    \midrule
    MASt3R-SLAM~\cite{murai2024_mast3rslam} & -- & 0.047 & 0.046 & 0.044 & -- & 0.154 & 0.216 & 0.243 & -- & 1.512 & 1.752 & 2.192 \\
    \midrule
    CUT3R~\cite{wang2025continuous} & 0.055 & 0.060 & 0.056 & 0.059 & 0.256 & 0.286 & 0.400 & 0.558 & 1.956 & 2.084 & 2.585 & 2.711 \\
    TTT3R~\cite{chen2025ttt3r} & 0.051 & 0.059 & 0.056 & 0.056 & 0.152 & \second{0.175} & 0.214 & 0.388 & 1.885 & 1.939 & 2.352 & 2.410 \\
    StreamVGGT~\cite{streamVGGT} & 0.053 & 0.040 & 0.046 & \second{0.046} & 0.322 & 0.182 & 0.231 & 0.524 & 1.198 & \second{1.135} & \first{1.286} & 2.147 \\
    STream3R~\cite{stream3r2025} & 0.057 & 0.040 & 0.045 & 0.047 & 0.117 & 0.176 & \second{0.173} & \second{0.208} & \first{0.911} & 1.152 & 1.417 & 2.236 \\
    LongStream~\cite{cheng2026longstream} & 0.084 & 0.055 & 0.055 & 0.049 & 1.729 & 0.247 & 0.235 & 0.303 & 1.890 & 1.381 & 1.872 & 2.194 \\
    HorizonStream~\cite{cheng2026horizonstream} & \first{0.033} & \second{0.032} & \second{0.039} & \second{0.046} & \first{0.068} & 0.191 & 0.246 & 0.382 & 1.048 & 1.310 & 1.570 & \second{1.961} \\
    \midrule
    \textbf{\method (Ours)} & \second{0.039} & \first{0.030} & \first{0.032} & \first{0.033} & \second{0.084} & \first{0.106} & \first{0.135} & \first{0.147} & \second{1.032} & \first{1.046} & \second{1.343} & \first{1.742} \\
    \bottomrule
  \end{tabular}
  \caption{\textbf{Results on \dataset at each turbidity level.}
    Each value is the mean over the scenes and, for T1 to T3, over blue, green, and yellow water.
    MASt3R-SLAM is run on the sequences in water only.
    On the outdoor scenes, depth in water is evaluated within the visibility range.
    Among the streaming methods, the best and second-best results are highlighted in dark and light green.}
  \label{tab:supp:levels}
\end{table*}

\section{Results on every sequence of FLSea-VI}
\label{sec:supp:flsea}

\Cref{tab:supp:flsea} lists the depth errors on each of the 12 sequences of FLSea-VI.
\method has the lowest sequence-level depth error among the streaming methods on 8 of the 12 sequences.
Its error stays between 0.122 and 0.265 over all sequences, whereas the largest error of each streaming baseline over the 12 sequences lies between 0.418 and 1.896.

\begin{table*}[p]
  \centering
  \footnotesize
  \setlength{\tabcolsep}{2pt}
  \begin{tabularx}{\textwidth}{c@{\hspace{6pt}}l*{4}{Y}@{\hspace{8pt}}*{8}{Y}@{\hspace{8pt}}Y}
    \toprule
    & & \multicolumn{13}{c}{Sequence-level depth error$\downarrow$} \\
    \cmidrule(lr){3-15}
    & & \multicolumn{4}{c}{Canyons} & \multicolumn{8}{c}{Red Sea} & \\
    \cmidrule(lr){3-6}\cmidrule(lr){7-14}
    & Method & \shortstack{Flat-\\iron} & \shortstack{Horse\\canyon} & \shortstack{Tiny\\canyon} & \shortstack{U\\canyon} & \shortstack{Big dice\\loop} & \shortstack{Coral\\table} & \shortstack{Cross\\pyramid} & \shortstack{Dice\\path} & \shortstack{Land-\\ward} & \shortstack{North-\\east} & \shortstack{Pier\\path} & \shortstack{Sub\\pier} & Mean \\
    \midrule
    \multirow{3}{*}{\rotatebox[origin=c]{90}{\scriptsize Offline}} & Wat3R~\cite{wat3r} & 0.102 & 0.430 & 0.312 & 0.135 & 0.225 & 0.283 & 0.414 & 0.235 & 0.141 & 0.388 & 0.454 & 0.350 & 0.289 \\
    & $\pi^3$~\cite{wang2025pi} & 0.226 & 0.363 & 0.198 & 0.269 & 0.170 & 0.215 & 0.299 & 0.105 & 0.243 & 0.249 & 0.222 & 0.063 & 0.219 \\
    & VGGT~\cite{wang2025vggt} & 0.169 & 1.458 & 0.431 & 0.226 & 0.694 & 0.425 & 1.024 & 0.647 & 0.200 & 0.533 & 0.439 & 0.671 & 0.577 \\
    \midrule
    \multirow{2}{*}{\rotatebox[origin=c]{90}{\scriptsize SLAM}} & \rule{0pt}{2.3ex}MASt3R-SLAM~\cite{murai2024_mast3rslam} & 0.328 & 0.733 & 0.389 & 0.381 & 0.302 & 0.355 & 0.305 & 0.317 & 0.423 & 0.248 & 0.384 & 0.335 & 0.375 \\
    & \rule[-1.0ex]{0pt}{1.0ex}WaterSplat-SLAM~\cite{wang2026watersplatslam} & 0.289 & 0.631 & 0.269 & 0.563 & 0.310 & 0.183 & 0.172 & 0.257 & 0.407 & 0.283 & 0.282 & 0.256 & 0.325 \\
    \midrule
    \multirow{7}{*}{\rotatebox[origin=c]{90}{\scriptsize Streaming}} & CUT3R~\cite{wang2025continuous} & 0.401 & 1.148 & 0.741 & 0.678 & 0.353 & 0.312 & 0.379 & 0.730 & 0.266 & 0.272 & 0.261 & 0.420 & 0.497 \\
    & TTT3R~\cite{chen2025ttt3r} & 0.258 & 0.638 & 0.839 & 0.530 & 0.318 & 0.340 & 0.436 & 0.810 & 0.255 & 0.228 & 0.275 & 0.370 & 0.441 \\
    & StreamVGGT~\cite{streamVGGT} & 0.483 & \second{0.406} & \second{0.239} & \second{0.200} & 0.321 & 0.271 & 1.896 & 0.342 & 0.264 & \second{0.161} & 0.326 & 0.274 & 0.432 \\
    & STream3R~\cite{stream3r2025} & \first{0.121} & 0.453 & 0.286 & 0.213 & 0.266 & \second{0.264} & 0.555 & 0.472 & \first{0.152} & 0.659 & 0.332 & 0.543 & 0.360 \\
    & LongStream~\cite{cheng2026longstream} & 0.224 & 0.418 & 0.386 & 0.240 & \first{0.172} & 0.337 & \second{0.203} & \second{0.192} & 0.220 & 0.256 & \first{0.154} & \second{0.185} & \second{0.249} \\
    & HorizonStream~\cite{cheng2026horizonstream} & 0.214 & 0.435 & 0.453 & 0.259 & 0.283 & 0.305 & 0.280 & 0.285 & 0.228 & 0.443 & 0.271 & 0.193 & 0.304 \\
    \cmidrule(l){2-15}
    & \textbf{\method (Ours)} & \second{0.169} & \first{0.192} & \first{0.123} & \first{0.192} & \second{0.265} & \first{0.141} & \first{0.175} & \first{0.122} & \second{0.200} & \first{0.157} & \second{0.173} & \first{0.139} & \first{0.171} \\
    \bottomrule
  \end{tabularx}

  \vspace{10pt}

  \begin{tabularx}{\textwidth}{c@{\hspace{6pt}}l*{4}{Y}@{\hspace{8pt}}*{8}{Y}@{\hspace{8pt}}Y}
    \toprule
    & & \multicolumn{13}{c}{Per-frame depth error$\downarrow$} \\
    \cmidrule(lr){3-15}
    & & \multicolumn{4}{c}{Canyons} & \multicolumn{8}{c}{Red Sea} & \\
    \cmidrule(lr){3-6}\cmidrule(lr){7-14}
    & Method & \shortstack{Flat-\\iron} & \shortstack{Horse\\canyon} & \shortstack{Tiny\\canyon} & \shortstack{U\\canyon} & \shortstack{Big dice\\loop} & \shortstack{Coral\\table} & \shortstack{Cross\\pyramid} & \shortstack{Dice\\path} & \shortstack{Land-\\ward} & \shortstack{North-\\east} & \shortstack{Pier\\path} & \shortstack{Sub\\pier} & Mean \\
    \midrule
    \multirow{3}{*}{\rotatebox[origin=c]{90}{\scriptsize Offline}} & Wat3R~\cite{wat3r} & 0.047 & 0.066 & 0.068 & 0.043 & 0.040 & 0.055 & 0.044 & 0.037 & 0.039 & 0.054 & 0.042 & 0.047 & 0.049 \\
    & $\pi^3$~\cite{wang2025pi} & 0.080 & 0.078 & 0.075 & 0.091 & 0.045 & 0.045 & 0.041 & 0.042 & 0.055 & 0.054 & 0.041 & 0.045 & 0.058 \\
    & VGGT~\cite{wang2025vggt} & 0.074 & 0.083 & 0.096 & 0.081 & 0.058 & 0.094 & 0.072 & 0.054 & 0.048 & 0.074 & 0.051 & 0.065 & 0.071 \\
    \midrule
    \multirow{2}{*}{\rotatebox[origin=c]{90}{\scriptsize SLAM}} & \rule{0pt}{2.3ex}MASt3R-SLAM~\cite{murai2024_mast3rslam} & 0.104 & 0.121 & 0.117 & 0.134 & 0.082 & 0.112 & 0.085 & 0.075 & 0.085 & 0.101 & 0.076 & 0.082 & 0.098 \\
    & \rule[-1.0ex]{0pt}{1.0ex}WaterSplat-SLAM~\cite{wang2026watersplatslam} & 0.103 & 0.106 & 0.103 & 0.137 & 0.097 & 0.080 & 0.067 & 0.067 & 0.073 & 0.099 & 0.071 & 0.082 & 0.090 \\
    \midrule
    \multirow{7}{*}{\rotatebox[origin=c]{90}{\scriptsize Streaming}} & CUT3R~\cite{wang2025continuous} & 0.138 & 0.176 & 0.152 & 0.175 & 0.168 & 0.113 & 0.112 & 0.121 & 0.136 & 0.141 & 0.121 & 0.135 & 0.141 \\
    & TTT3R~\cite{chen2025ttt3r} & 0.149 & 0.161 & 0.136 & 0.144 & 0.153 & 0.111 & 0.103 & 0.120 & 0.120 & 0.135 & 0.115 & 0.128 & 0.131 \\
    & StreamVGGT~\cite{streamVGGT} & \first{0.069} & \first{0.080} & \first{0.090} & 0.087 & \second{0.064} & 0.092 & 0.090 & \first{0.063} & \first{0.052} & 0.080 & 0.059 & 0.075 & 0.075 \\
    & STream3R~\cite{stream3r2025} & \second{0.074} & \second{0.082} & \second{0.092} & 0.089 & \first{0.061} & \first{0.057} & 0.061 & \second{0.067} & \second{0.057} & \second{0.079} & \first{0.053} & \second{0.071} & \first{0.070} \\
    & LongStream~\cite{cheng2026longstream} & 0.086 & 0.086 & 0.095 & 0.090 & 0.071 & \second{0.068} & \first{0.046} & 0.068 & 0.064 & 0.092 & 0.064 & 0.081 & 0.076 \\
    & HorizonStream~\cite{cheng2026horizonstream} & 0.083 & 0.093 & 0.099 & \second{0.083} & 0.073 & 0.076 & 0.054 & 0.086 & 0.072 & 0.082 & 0.059 & \first{0.068} & 0.077 \\
    \cmidrule(l){2-15}
    & \textbf{\method (Ours)} & 0.077 & 0.085 & 0.094 & \first{0.079} & 0.071 & \second{0.068} & \second{0.051} & 0.070 & 0.068 & \first{0.076} & \second{0.058} & \first{0.068} & \second{0.072} \\
    \bottomrule
  \end{tabularx}
  \caption{\textbf{Depth errors on every sequence of FLSea-VI.}
    Among the streaming methods, the best and second-best results are highlighted in dark and light green.}
  \label{tab:supp:flsea}
\end{table*}

\section{Camera trajectories}
\label{sec:supp:trajectories}

\Cref{fig:supp:traj:turbid3d,fig:supp:traj:flsea,fig:supp:traj:water3d} show estimated camera trajectories of the seven streaming methods.
On \dataset at the highest turbidity level (\cref{fig:supp:traj:turbid3d}), \method has the lowest trajectory error on all eight sequences, between 0.19\,m and 0.75\,m, compared with 0.46\,m to 2.44\,m for the baselines.
On the sequences of FLSea-VI in \cref{fig:supp:traj:flsea}, which include all four sequences of Canyons, and on the scenes of Water3D in \cref{fig:supp:traj:water3d}, where only 20 views of a scene are given, the trajectory of \method is the closest to the reference.

\newcommand{\trajcaption}{The reference trajectory is shown in black and the estimated trajectory in orange after Sim(3) alignment, with the absolute trajectory error above each panel.}

\begin{figure*}[p]
  \centering
  \includegraphics[width=\textwidth]{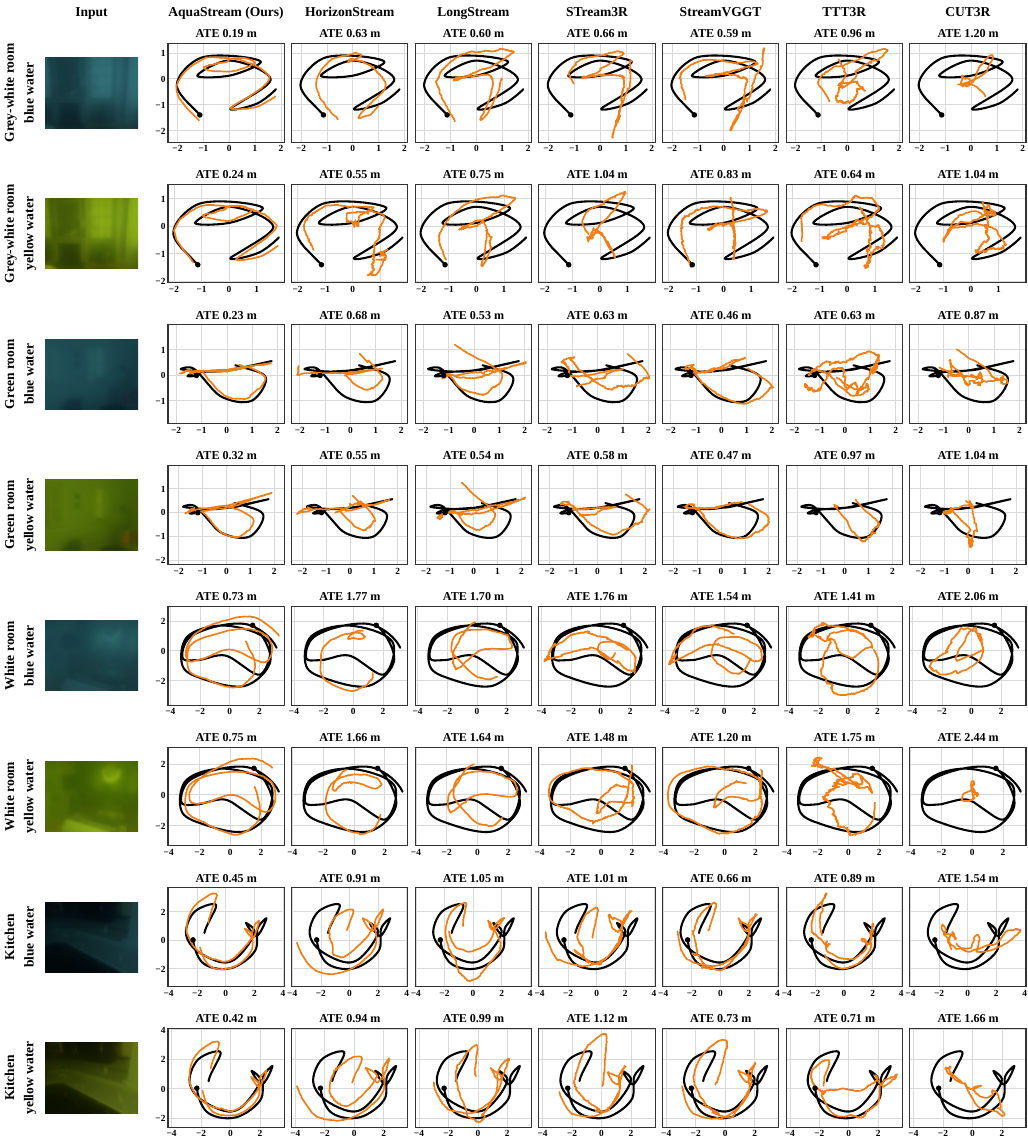}
  \caption{\textbf{Camera trajectories on \dataset at the highest turbidity level.} \trajcaption{} Axes are in meters.}
  \label{fig:supp:traj:turbid3d}
\end{figure*}

\begin{figure*}[p]
  \centering
  \includegraphics[width=\textwidth]{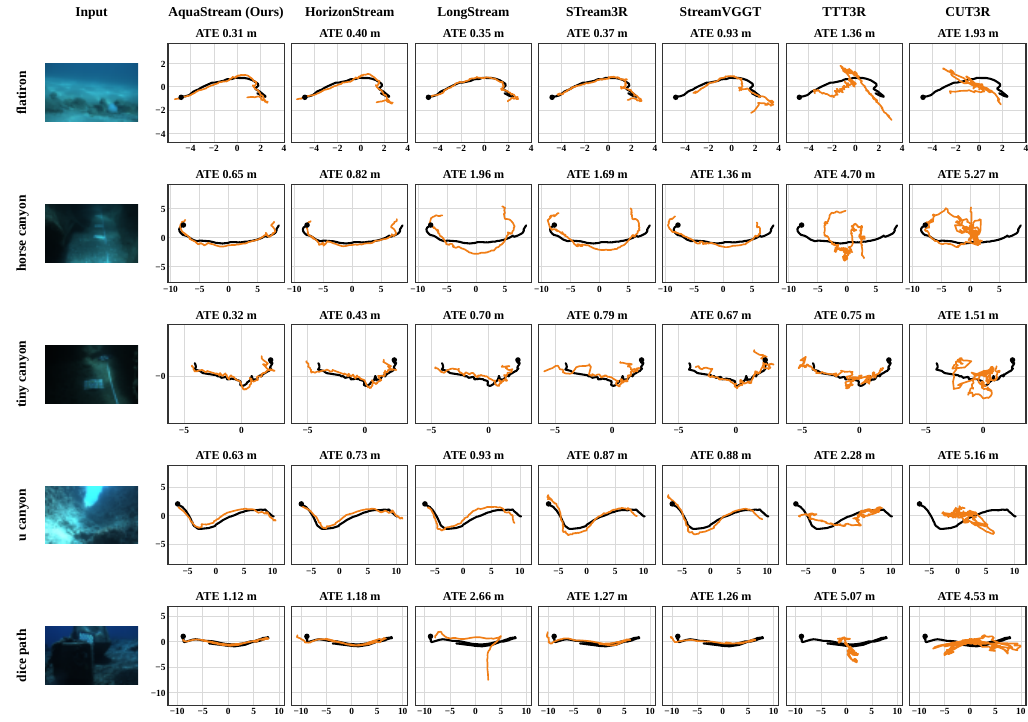}
  \caption{\textbf{Camera trajectories on five sequences of FLSea-VI.} \trajcaption{} Axes are in meters.}
  \label{fig:supp:traj:flsea}
\end{figure*}

\begin{figure*}[p]
  \centering
  \includegraphics[width=\textwidth]{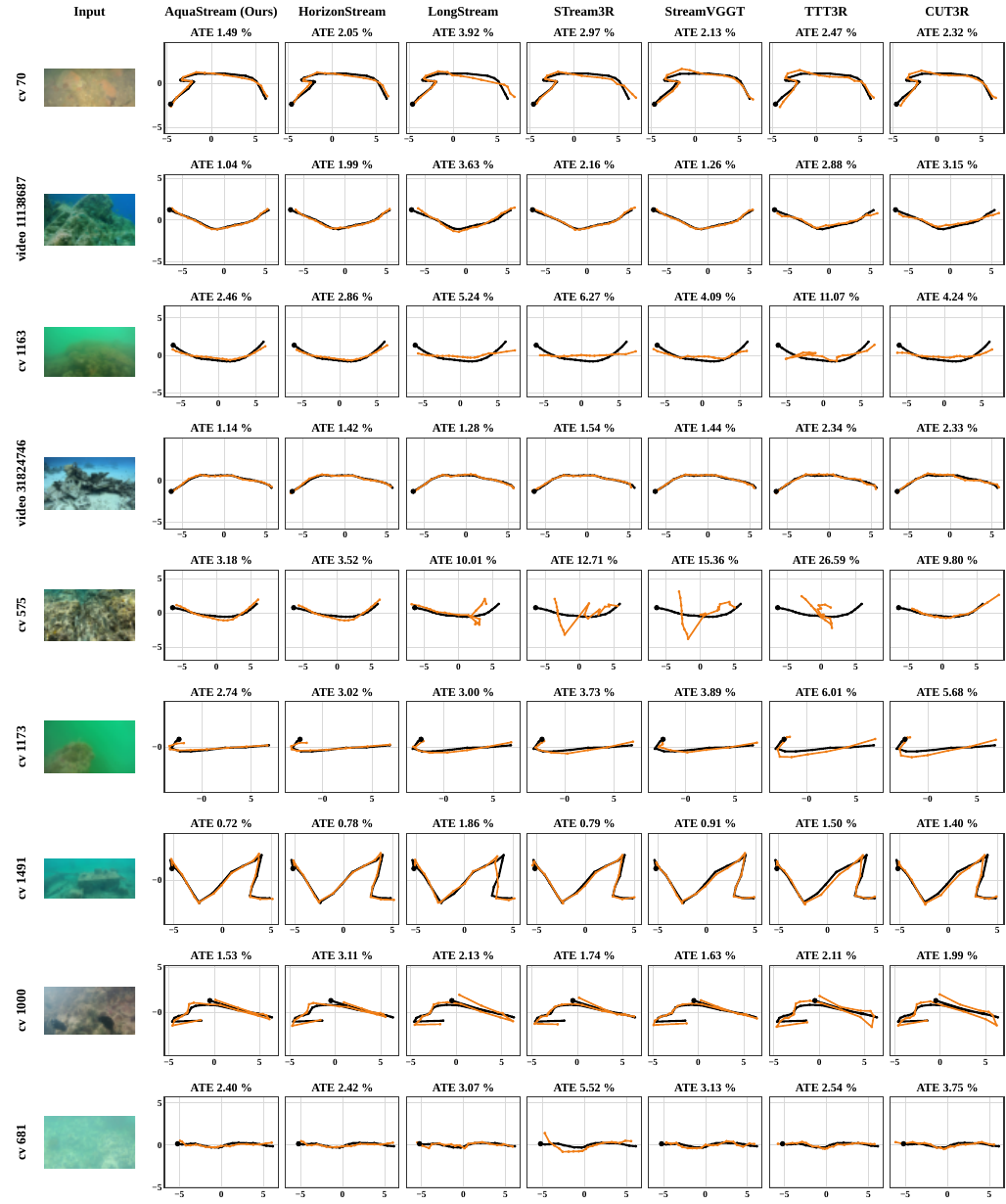}
  \caption{\textbf{Camera trajectories on nine scenes of Water3D with 20 views per scene.} \trajcaption{} The reference poses have no metric scale, so the error is given relative to the path length.}
  \label{fig:supp:traj:water3d}
\end{figure*}

\section{Depth maps}
\label{sec:supp:depth}

\begin{figure*}[p]
  \centering
  \includegraphics[width=\textwidth]{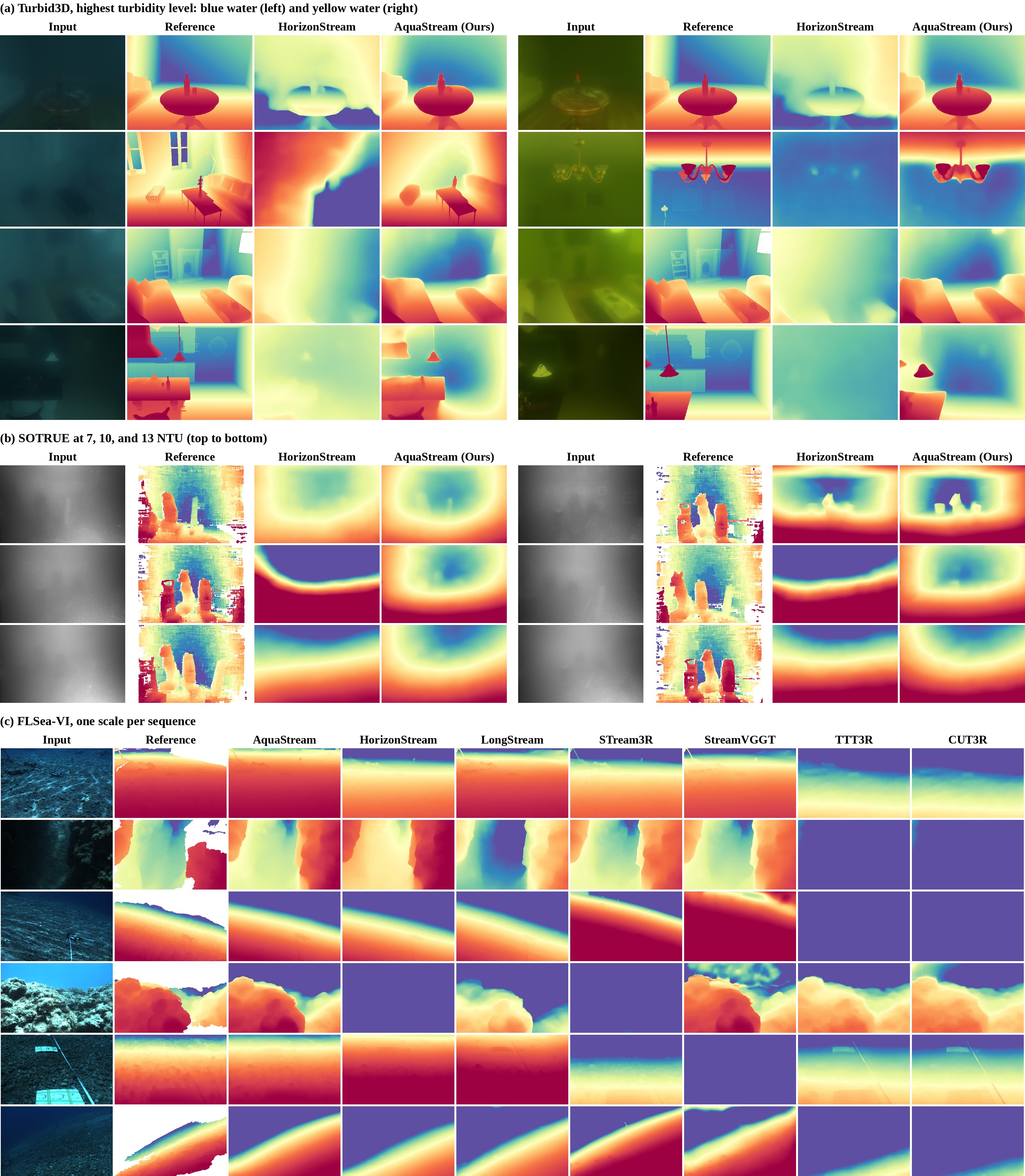}
  \caption{\textbf{Depth maps.}
    (a) Four indoor scenes of \dataset at the highest turbidity level, in blue and in yellow water.
    (b) Two frames of SOTRUE at each of 7, 10, and 13 NTU.
    (c) Six frames of FLSea-VI.
    A row shares one color scale, from near (red) to far (blue), and the reference is white where it has no depth.
    In (a) and (b), every prediction is aligned to the reference of the frame with a single scale. In (c), it is aligned with a single scale for the whole sequence.}
  \label{fig:supp:depth}
\end{figure*}

\Cref{fig:supp:depth} shows predicted depth maps.
On \dataset at the highest turbidity level, the depth of the backbone loses the structure of the scene, whereas \method recovers the layout of the reference.
On SOTRUE, the difference is largest at 10 NTU, where the backbone no longer separates the objects from the background.
On FLSea-VI, each prediction is shown with a single scale for its whole sequence: the depth of the baselines is too near or too far in these frames because their scale has drifted, whereas the scale of \method remains consistent.

\section{Point clouds}
\label{sec:supp:clouds}

\begin{figure*}[p]
  \centering
  \includegraphics[width=\textwidth]{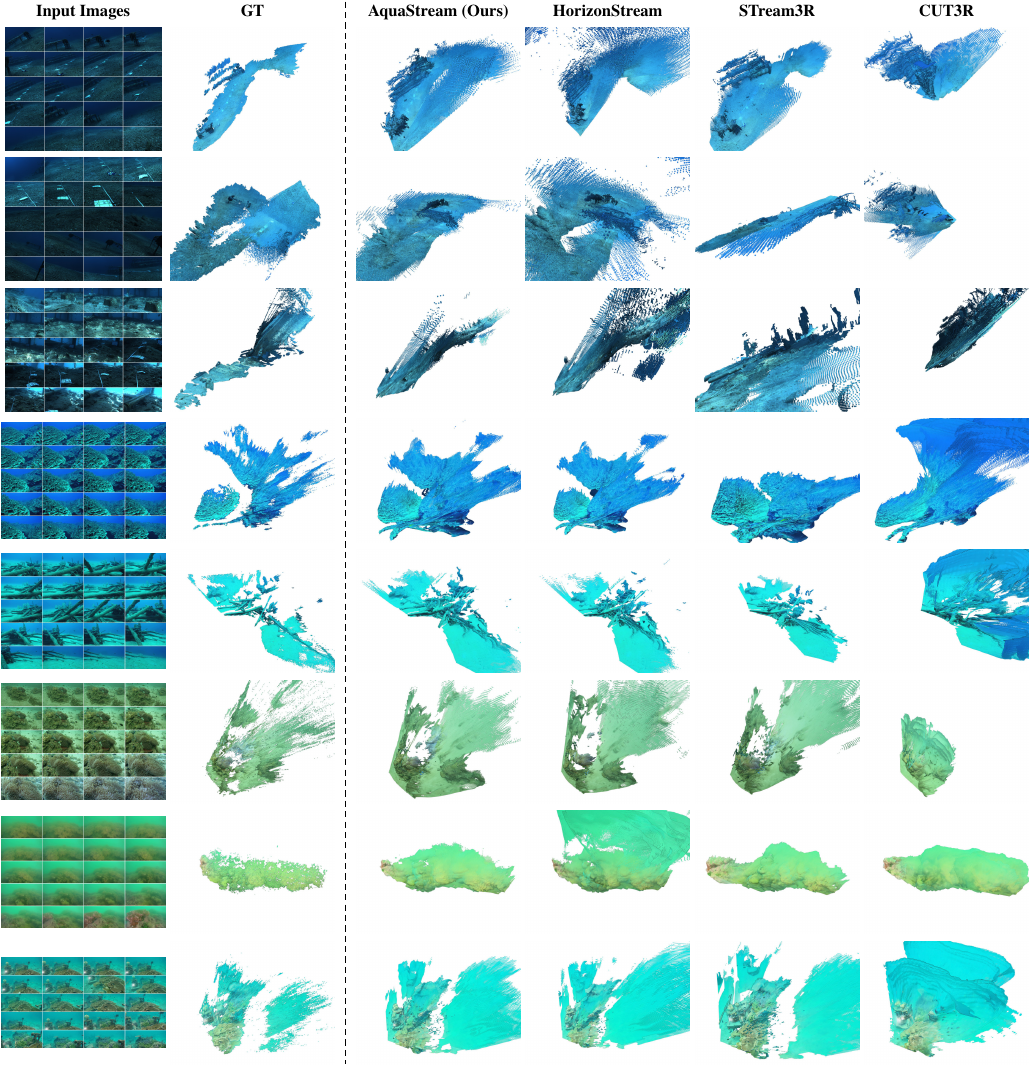}
  \caption{\textbf{Point clouds.}
    Rows 1 to 3 are sequences of FLSea-VI and rows 4 to 8 are scenes of Water3D.
    Each row shows the input frames, the reference, and the reconstructions of four streaming methods from the same viewpoint.}
  \label{fig:supp:clouds}
\end{figure*}

\Cref{fig:supp:clouds} compares the point clouds of \method with those of three streaming methods on further sequences of FLSea-VI and scenes of Water3D.
On these examples, the point clouds of \method are the closest to the reference, whereas those of the baselines are distorted or contain points in open water.

\section{Further examples of the three modules}
\label{sec:supp:modules}

\begin{figure*}[t]
  \centering
  \includegraphics[width=\textwidth]{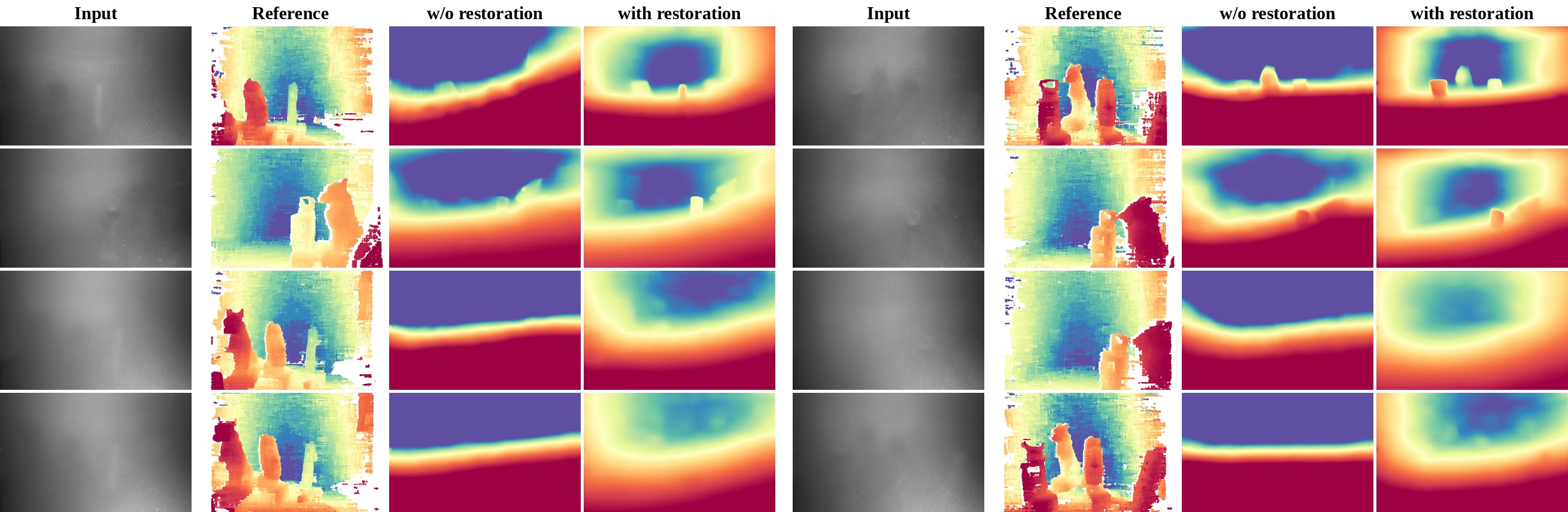}
  \caption{\textbf{Feature restoration.}
    Frames of SOTRUE at 7 NTU (top two rows) and 10 NTU (bottom two rows), with the reference depth and the depth of \method without and with feature restoration.
    Colors and alignment as in \cref{fig:supp:depth}(b).}
  \label{fig:supp:restoration}
\end{figure*}

\paragraph{Feature restoration.}
\Cref{fig:supp:restoration} shows depth maps of \method without and with feature restoration on frames of SOTRUE at 7 and 10 NTU.
Without feature restoration, the predicted depth reduces to a smooth ramp and the objects are lost.
With it, the layout of the scene is recovered, and the depth error of the frames shown decreases from between 0.31 and 1.17 to between 0.16 and 0.24.

\begin{figure*}[t]
  \centering
  \includegraphics[width=\textwidth]{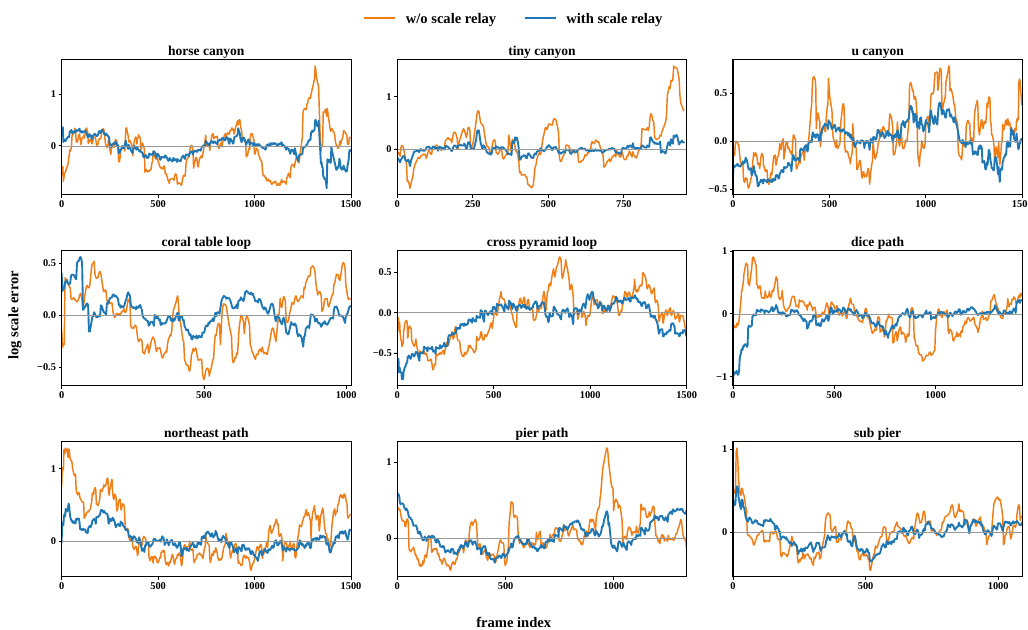}
  \caption{\textbf{Scale relay.}
    Scale error of each frame on nine sequences of FLSea-VI, without and with scale relay.
    The scale error is the logarithm of the median ratio between the predicted and the reference depth of a frame, minus its median over the sequence. A flat curve means a consistent scale.}
  \label{fig:supp:scale}
\end{figure*}

\paragraph{Scale relay.}
\Cref{fig:supp:scale} plots the scale error of every frame on nine sequences of FLSea-VI.
Without scale relay, the scale changes abruptly from chunk to chunk, by a factor of more than two in several sequences.
With scale relay, the curves are much flatter: the standard deviation of the error decreases on all nine sequences, \eg, from 0.41 to 0.10 on tiny canyon and from 0.39 to 0.16 on northeast path.

\begin{figure*}[t]
  \centering
  \includegraphics[width=\textwidth]{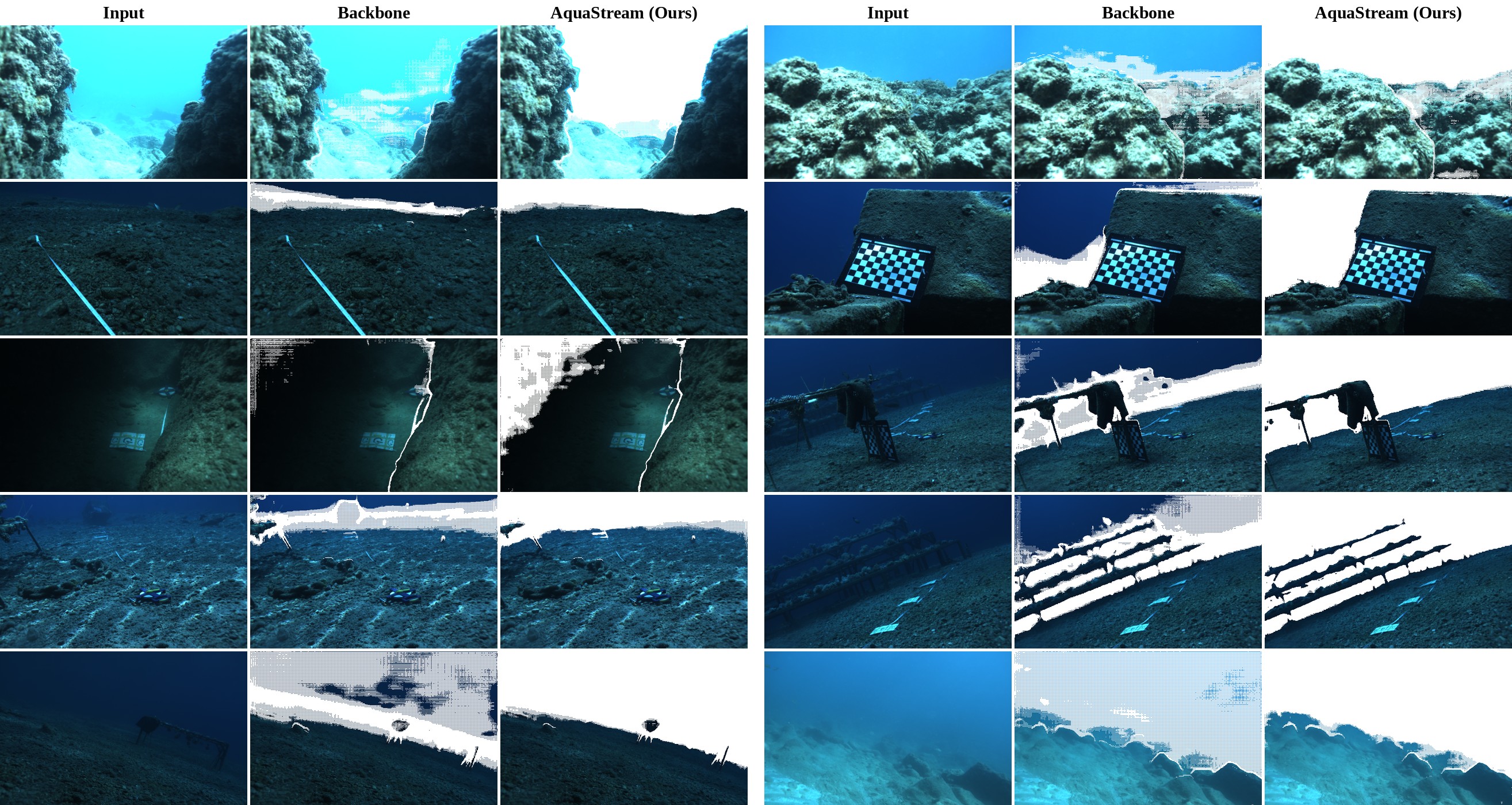}
  \caption{\textbf{Open-water filtering.}
    Ten frames of FLSea-VI with the pixels kept by the backbone and by \method; removed pixels are white.
    The confidence of each model is thresholded so that 95\% of the pixels with reference depth are kept.}
  \label{fig:supp:openwater}
\end{figure*}

\paragraph{Open-water filtering.}
\Cref{fig:supp:openwater} shows which pixels are kept when the confidence of the backbone and that of \method are thresholded so that each keeps 95\% of the pixels with reference depth.
On the frames shown, \method removes 70\% to 96\% of the pixels without reference depth, whereas the backbone removes only 8\% to 71\%.

\section{Video}
\label{sec:supp:video}

The supplementary video shows \method and its backbone, HorizonStream, on four sequences of FLSea-VI (coral table loop, sub pier, tiny canyon, and cross pyramid loop).
For each input frame, it shows the frame, the depth map predicted by \method, and the point clouds and camera trajectories that the two models have reconstructed up to that frame, from a fixed viewpoint.
The points of a frame are not changed once they are added.

\end{document}